\documentclass[10pt,letterpaper]{applemlr}

\usepackage{amsmath,amssymb,mathtools,xspace,enumitem,url}
\usepackage{longtable,array,tabularx,alltt,float,needspace,colortbl,wrapfig}
\usepackage{fix-cm}
\usepackage{pifont}
\usepackage{adjustbox}
\usepackage{tikz}
\usetikzlibrary{arrows.meta,positioning,calc,fit,backgrounds}
\usepackage{pgfplots}
\pgfplotsset{compat=1.17}

\newcolumntype{L}[1]{>{\raggedright\arraybackslash}p{#1}}
\newcolumntype{C}[1]{>{\centering\arraybackslash}p{#1}}
\newcolumntype{Y}{>{\raggedright\arraybackslash}X}
\newcolumntype{R}{>{\raggedleft\arraybackslash}X}
\definecolor{kblue}{HTML}{2369A8}
\definecolor{korange}{HTML}{D87525}
\definecolor{kpale}{HTML}{EEF5FA}
\definecolor{titlegray}{HTML}{F2F2F2}
\definecolor{titleink}{HTML}{231924}
\definecolor{brandprimary}{HTML}{C81A4A}
\definecolor{brandsecondary}{HTML}{D97A08}
\definecolor{cmarkgreen}{HTML}{1E8E3E}
\definecolor{xmarkred}{HTML}{D93025}
\definecolor{codegray}{rgb}{0.45,0.45,0.45}
\definecolor{oursblue}{HTML}{2369A8}
\definecolor{warm}{HTML}{D87525}
\colorlet{acc}{kblue}
\colorlet{acc2}{korange}
\colorlet{oursrow}{kpale}

\hypersetup{
  colorlinks=true,
  linkcolor=kblue,
  citecolor=kblue,
  urlcolor=kblue,
  pdftitle={NetScribe: Learning to Write Robot Policy Networks from Expert Networks},
  pdfauthor={Wenzhen Li, Haojian Huang, Xiaofang Wu, Chenxu Zhang, Yunlong Jia, Weitao Ma, Xinjie Zhi, Peiwen Wu, Ming Li, Dongfu Yin}
}

\newcommand{\method}{NetScribe\xspace}

\makeatletter
\DeclareRobustCommand\onedot{\futurelet\@let@token\@onedot}
\def\@onedot{\ifx\@let@token.\else.\null\fi\xspace}

 \def\vs{\emph{vs}\onedot}

\makeatother

\titlespacing*{\section}{0pt}{1.9ex plus .35ex minus .2ex}{0.75ex}
\titlespacing*{\subsection}{0pt}{1.5ex plus .3ex minus .2ex}{0.55ex}
\titlespacing*{\subsubsection}{0pt}{1.2ex plus .25ex minus .2ex}{0.45ex}
\titlespacing*{\paragraph}{0pt}{0.90ex plus .25ex minus .15ex}{0.55em}

\AtBeginDocument{%
  \setlength{\abovedisplayskip}{5.5pt plus 1.5pt minus 1.5pt}%
  \setlength{\belowdisplayskip}{5.5pt plus 1.5pt minus 1.5pt}%
}
\setlist{itemsep=0.5pt, topsep=1.2pt, parsep=0pt, leftmargin=*}

\allowdisplaybreaks[1]


\newlength{\colw}
\AtBeginDocument{\setlength{\colw}{0.86\textwidth}}

\newcommand{\fitwide}[1]{\adjustbox{max width=\textwidth}{#1}}

\newcommand{\suppbanner}{%
  \begin{tcolorbox}[enhanced,frame hidden,colback=titlegray,arc=12pt,
    left=10pt,right=10pt,top=6.5pt,bottom=6.5pt,before skip=0pt,after skip=8pt]
    \linespread{1.0}\selectfont
    \setlength{\parindent}{0pt}\setlength{\parskip}{0pt}
    \begin{minipage}[c]{0.81\linewidth}
      \raggedright\fontfamily{comfortaa}\fontseries{b}\fontsize{13.8}{17.4}\selectfont\color{titleink}%
      \raisebox{-0.03em}{\includegraphics[height=0.77em]{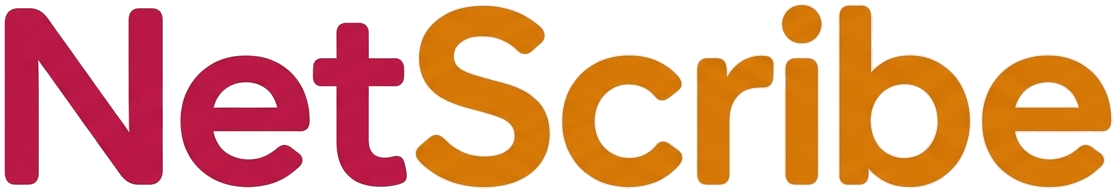}}%
      \hspace{0.08em}\textcolor{brandprimary}{\flatroundbox[1.02][0.90]{:}}\hspace{0.20em}%
      \flatroundwrap[1.01][0.90]{Learning to Write Robot Policy Networks from Expert Networks}\par
      \vspace{3.5pt}
      {\sffamily\fontseries{eb}\fontsize{10.0}{12.0}\selectfont\color{kblue}\flatroundbox[1.04][0.84]{Supplementary Material}}
    \end{minipage}\hfill
    \begin{minipage}[c]{0.15\linewidth}
      \centering
      \includegraphics[width=\linewidth]{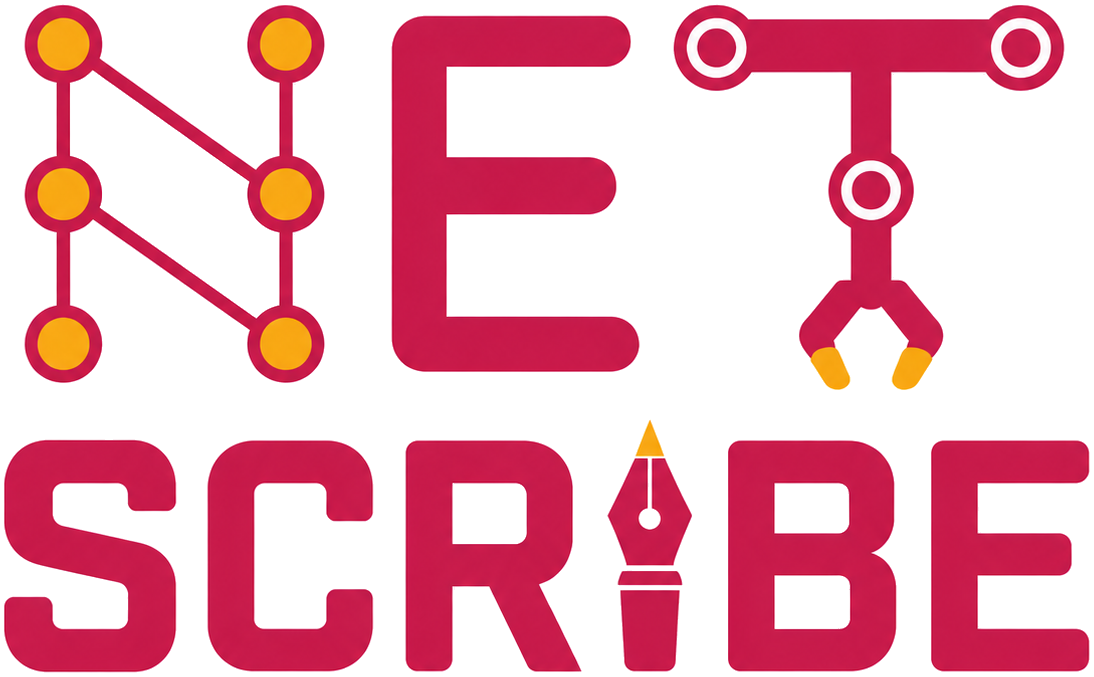}
    \end{minipage}
  \end{tcolorbox}
}

\newcommand{\figsans}{\sffamily\selectfont}
\newcommand{\fighead}[1]{{\sffamily\fontseries{eb}\selectfont\flatroundbox[1.04][0.83]{#1}}}
\newcommand{\figsubhead}[1]{{\sffamily\fontseries{b}\selectfont\flatroundbox[1.03][0.85]{#1}}}
\newcommand{\figfont}{%
  \renewcommand\tiny{\fontsize{5.4}{6.5}\selectfont}%
  \renewcommand\scriptsize{\fontsize{7.0}{8.4}\selectfont}%
  \renewcommand\footnotesize{\fontsize{8.0}{9.6}\selectfont}%
  \renewcommand\small{\fontsize{9.0}{10.8}\selectfont}%
  \renewcommand\normalsize{\fontsize{10.0}{12.0}\selectfont}%
  \renewcommand\large{\fontsize{11.5}{13.5}\selectfont}%
  \figsans\normalsize}

\newcommand{\urlproject}{https://primorlee.github.io/NetScribe/}
\newcommand{\urlcode}{https://github.com/primorLee/NetScribe}
\newcommand{\urlweights}{https://huggingface.co/wenqqqq/NetScribe}
\newcommand{\urldata}{https://huggingface.co/datasets/wenqqqq/NetScribe}

\newcommand{\linkicon}[1]{\raisebox{-0.22em}{#1}}

\newcommand{\projectlinks}{%
  \href{\urlproject}{\linkicon{\includegraphics[height=1.14em]{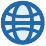}}\hspace{0.32em}\sffamily\fontseries{b}\selectfont Project Page}\hspace{1.45em}%
  \href{\urlcode}{\linkicon{\includegraphics[height=1.14em]{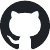}}\hspace{0.32em}\sffamily\fontseries{b}\selectfont Code}\hspace{1.45em}%
  \href{\urlweights}{\linkicon{\includegraphics[height=1.14em]{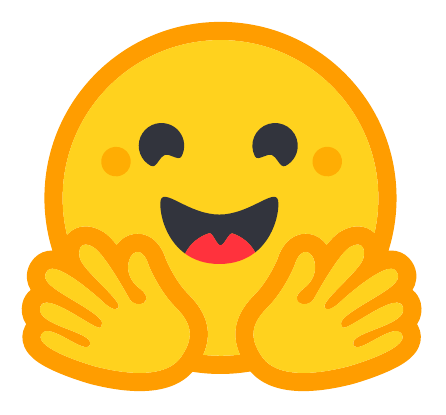}}\hspace{0.32em}\sffamily\fontseries{b}\selectfont Weights}\hspace{1.45em}%
  \href{\urldata}{\linkicon{\includegraphics[height=1.14em]{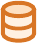}}\hspace{0.32em}\sffamily\fontseries{b}\selectfont Data}}

\DeclareRobustCommand{\projectleadmark}{%
  \raisebox{0.04em}{\begin{tikzpicture}[x=0.82em,y=0.82em,baseline=0pt]
    \fill[brandprimary] (0,0) -- (0,0.52) -- (0.28,0.28) -- (0.50,0.64) -- (0.72,0.28) -- (1.00,0.52) -- (1.00,0) -- cycle;
  \end{tikzpicture}}}

\renewcommand\authorformat[2][]{\mbox{\sffamily\fontseries{b}\selectfont #2\textsuperscript{#1}}}
\author[1,2,*,\textdagger,\projectleadmark]{Wenzhen Li}
\author[3,4,*]{Haojian Huang}
\author[5,*]{Xiaofang Wu}
\author[6]{Chenxu Zhang}
\author[7]{Yunlong Jia}
\author[8]{Weitao Ma}
\author[9]{Xinjie Zhi}
\author[9]{Peiwen Wu}
\author[10]{Ming Li}
\author[11,\textdagger]{Dongfu Yin}

\renewcommand{\mymaketitle}{%
  \begin{tcolorbox}[enhanced,frame hidden,colback=titlegray,arc=12pt,
    left=10pt,right=10pt,top=7pt,bottom=7pt,before skip=0pt,after skip=0pt]
    \linespread{1.0}\selectfont
    \setlength{\parindent}{0pt}\setlength{\parskip}{0pt}
    \begin{minipage}[c]{0.80\linewidth}
      \raggedright\fontfamily{comfortaa}\fontseries{b}\fontsize{15.6}{19.6}\selectfont\color{titleink}%
      \raisebox{-0.03em}{\includegraphics[height=0.77em]{fig/netscribe_wordmark.png}}%
      \hspace{0.08em}\textcolor{brandprimary}{\flatroundbox[1.02][0.90]{:}}\hspace{0.22em}%
      \flatroundwrap[1.01][0.90]{Learning to Write Robot Policy Networks from Expert Networks}
    \end{minipage}\hfill
    \begin{minipage}[c]{0.175\linewidth}
      \centering
      \includegraphics[width=\linewidth]{fig/netscribe_icon.png}
    \end{minipage}\par\vspace{3.5pt}
    {\raggedright\fontsize{9.1}{11.0}\selectfont\authorlist\par}
    \vspace{2.5pt}
    {\raggedright\sffamily\color{fgcolor}\fontsize{7.8}{9.5}\selectfont
      \mbox{\textsuperscript{1}University of Macau}\quad
      \mbox{\textsuperscript{2}Qwen Team, Alibaba Group}\quad
      \mbox{\textsuperscript{3}The University of Hong Kong}\quad
      \mbox{\textsuperscript{4}The Hong Kong University of Science and Technology (GZ)}\quad
      \mbox{\textsuperscript{5}Hunan University}\quad
      \mbox{\textsuperscript{6}Imperial College London}\quad
      \mbox{\textsuperscript{7}University of Southern California}\quad
      \mbox{\textsuperscript{8}City University of Hong Kong}\quad
      \mbox{\textsuperscript{9}Southern University of Science and Technology}\quad
      \mbox{\textsuperscript{10}The Hong Kong University of Science and Technology}\quad
      \mbox{\textsuperscript{11}Guangdong Laboratory of Artificial Intelligence and Digital Economy (SZ)}\par
      \vspace{1.5pt}
      \textsuperscript{*}Equal contribution\qquad
      \textsuperscript{\textdagger}Corresponding author\qquad
      \textsuperscript{\projectleadmark}\,Project lead\par}
    \vspace{3.5pt}
    {\sffamily\fontsize{8.9}{10.3}\selectfont\projectlinks\hfill{\color{fgcolor!75}December 2026}\par}
    \vspace{3.5pt}
    {\fontsize{8.35}{9.75}\selectfont\abstractlist\par}
  \end{tcolorbox}
  \FloatBarrier
}

\abstract{Large language models (LLMs) enable zero-shot robotic control without task-specific training: given a language instruction, they either synthesize a control program or directly predict end-effector poses. While effective for quasi-static pick-and-place, both paradigms break down on dynamic and fine-grained manipulation, where the robot must react continuously to visual feedback at every control step. Generated code commits to motions before execution, whereas querying an LLM at control frequency is prohibitively slow. Learned visuomotor policies provide fast closed-loop reactivity, yet they sacrifice zero-shot generality: every unseen task requires new demonstrations and retraining. We ask whether a language model can combine both strengths by writing the policy network itself. We introduce \method, a vision-language model (VLM) that conditions on a language instruction and initial scene images to autoregressively emit a compact sequence of weight tokens; added to a shared base network, these weights instantiate a closed-loop visual policy that executes immediately with no demonstrations, reward, or gradient updates. Two designs make network writing learnable. First, a writable policy format places all tasks on a frozen visual encoder, a shared base network, and shared low-rank projections so every policy differs only by a short task delta in one coordinate system. Second, we supervise the writer with verified networks rather than trajectories: an automatic expert network factory begins from an LLM-scripted controller refined over simulation rollouts, distills it into a state-based policy via DAgger, improves it with PPO, and jointly distills the result into vision-based experts in the writable format. Across Meta-World, ManiSkill3, and RoboDojo, written networks reach 93.2\% success on seen tasks and 29.2\% zero-shot on held-out objects and tasks under the anytime-success protocol of Table~\ref{tab:main}, outperforming fine-tuned $\pi_{0.5}$ (17.8\%); restricting the average to unseen tasks yields 18.5\% versus 5.5\%. Under the separate fixed-goal, final-state protocol used for code generation, written networks outperform vision-based LLM code generators by over 30 points on dynamic and fine-grained manipulation, and held-out generalization improves steadily as the library of expert networks grows.}

\begin{document}

\maketitle

\vspace{10pt}
\begin{figure}[H]
  \centering
  \captionsetup{font=footnotesize,skip=6pt}
  \resizebox{\textwidth}{!}{\figfont\input{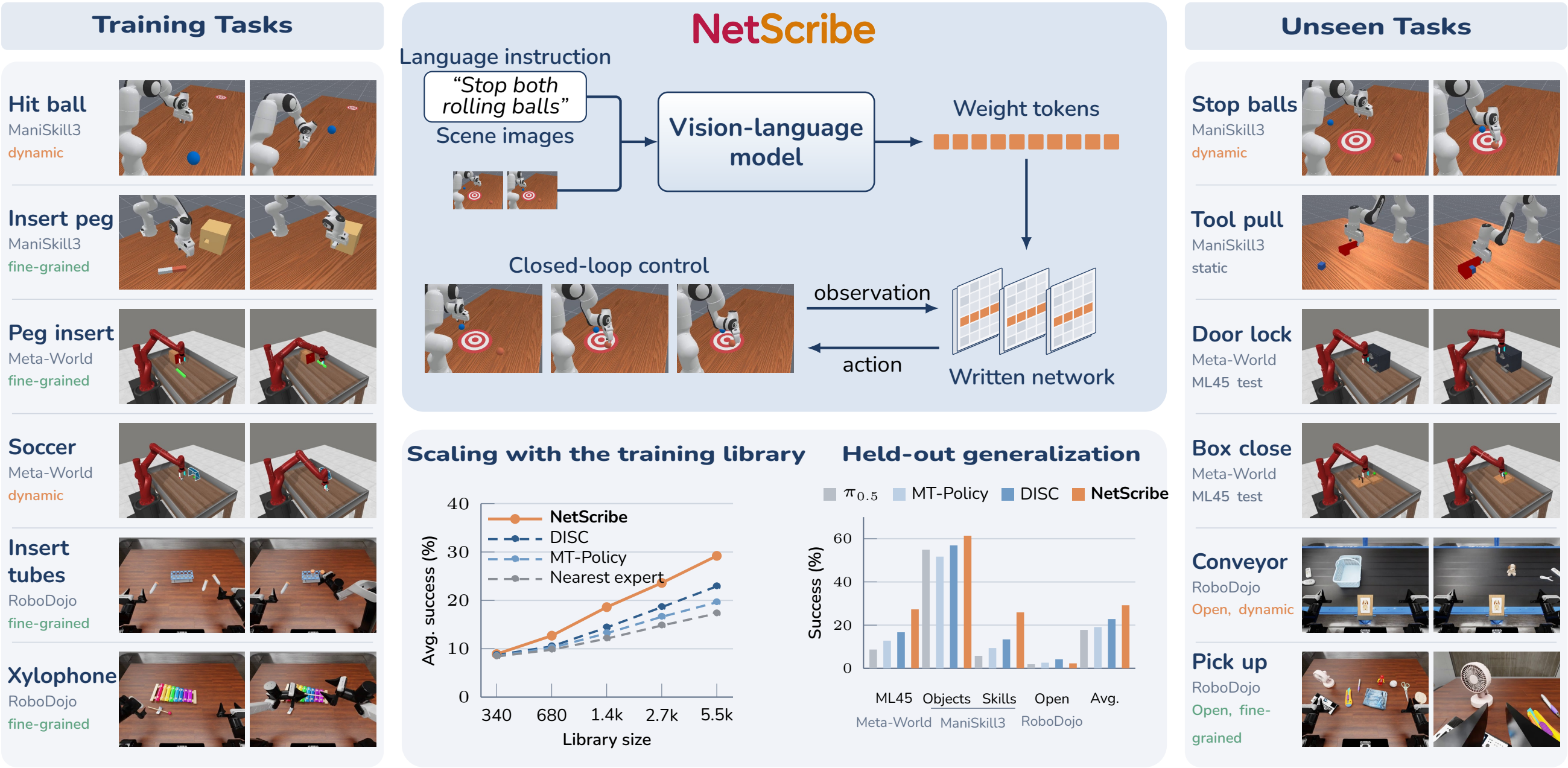}}
  \caption{\textbf{\method writes policy networks for manipulation tasks it has never seen.}
  \emph{Left:} seen (training) tasks from three benchmarks.
  \emph{Center:} inference on an unseen task. From a language instruction and scene images alone, the vision-language model writes a sequence of weight tokens; decoded and added to a base network shared by all tasks, they form the written network, which controls the robot in closed loop, zero-shot.
  \emph{Right:} unseen (held-out) tasks.
  \emph{Bottom left:} the average success rate on held-out objects and tasks scales with the number of expert networks. \emph{Bottom right:} zero-shot success rate on held-out objects and tasks across all three benchmarks.
  All thumbnails are simulator frames; the right-side rollouts show successful oracle experts.}
  \label{fig:teaser}
\end{figure}
\clearpage

\section{Introduction}
\label{sec:intro}

Large language models (LLMs) offer a practical interface for controlling robots without task-specific training.
Given a language instruction, an LLM either synthesizes a program that composes perception and motion primitives~\cite{liang2023code,singh2023progprompt,huang2023voxposer,capx2026,aspire2026,racap}, or directly predicts end-effector poses and in-context trajectories~\cite{kwon2024trajectory,yin2025roboprompt,astra2026robodojo,iclsurvey,jevwam,li2026wam}.
Deploying a robot on a new task then costs a single prompt rather than a newly collected dataset.

This convenience comes with a fundamental control bottleneck.
Both interfaces perform well when the scene stays static during execution, as in quasi-static pick-and-place, but they break down on dynamic and fine-grained manipulation.
Intercepting a moving ball, pushing with continuous feedback, or inserting a tight-clearance peg requires reacting to visual observations at every control step: generated code commits to open-loop motions before contact, while an LLM is far too slow to sit inside a high-frequency visual control loop.
Empirical studies highlight this gap: coding agents that solve most tasks from ground-truth state still score zero on peg insertion~\cite{faea2026,capx2026}, and frontier vision-language agents that command the end effector directly are weakest on precision and dynamic skills~\cite{astra2026robodojo,embodiedagentarena}.
Learned visuomotor policies supply the missing closed-loop reactivity, yet they exhibit the opposite limitation: every new task demands task-specific data and retraining, and even large vision-language-action (VLA) models generalize poorly outside their training tasks~\cite{wizard2026,chen2026robodojo}.

We ask whether a language model can bridge these two regimes by writing the policy network itself.
Writing weights from a prompt preserves single-query zero-shot deployment while handing execution to a fast closed-loop visuomotor policy.
Prior attempts to write weights with language models have been limited to tiny state-based game controllers produced by untrained frontier models~\cite{wsp2026sparks}.
Instruction-conditioned hypernetworks can also regress policy parameters~\cite{disc2026,tenet2026,wizard2026}, but they rely on separate regression heads trained on at most a hundred tasks within a single benchmark.
Here, we instead train a vision-language model (VLM) to write visual manipulation policy weights natively, token by token, and examine how its zero-shot generalization scales across benchmarks.

We introduce \method (Figure~\ref{fig:teaser}).
Conditioned on a language instruction and initial scene images, the VLM emits a short sequence of weight tokens; decoded and added to a shared base network, these weights form a closed-loop policy that controls the robot immediately without demonstrations, rewards, or test-time optimization.
Predicting policy weights directly is normally intractable because visuomotor networks have millions of parameters and independently trained models occupy incompatible coordinate systems.
Two designs make weight writing learnable.
\textbf{A writable policy format.}
All tasks share a frozen visual encoder, one base MLP, and shared low-rank projection matrices, differing only in a compact task delta of a few thousand parameters.
Every policy therefore resides in one aligned coordinate system, and each target is short enough for autoregressive token generation.
\textbf{Supervision from verified networks.}
Because the supervision target for writing a network is a working network, an automatic \emph{expert network factory} builds aligned experts for every training task.
A frontier LLM writes and iteratively refines a privileged scripted controller; DAgger~\cite{ross2011dagger} distills that script into a state-based policy, PPO~\cite{schulman2017ppo} boosts it to high reliability, and joint distillation compresses the resulting behaviors into vision-based experts in the writable format.
Even an occasionally succeeding script suffices to bootstrap reinforcement learning, and every training expert used as a writer label passes a closed-loop success threshold.
Using 4,890 verified vision experts across 163 training tasks as labels, we fine-tune the VLM with standard next-token prediction over weight tokens.

We evaluate simultaneously across held-out splits of Meta-World, ManiSkill3, and RoboDojo, comparing against fine-tuned $\pi_{0.5}$~\cite{pi05}, LLM code-generation and direct-control agents, and instruction-conditioned hypernetworks.
Our contributions are:
\vspace{-3pt}
\begin{itemize}
  \item \textbf{A framework for training a VLM to write policy networks}: a shared-basis writable format decomposing a visuomotor policy into one base network plus a compact task delta, paired with token-level training supervised directly by networks.
  \item \textbf{An expert network factory} that converts simulated tasks from LLM-written scripts into closed-loop-verified vision experts in the writable format, yielding a multi-simulator library of 5.5k expert networks (30 variants per task).
  \item \textbf{Empirical findings.} Written networks reach 93.2\% success across seen-task benchmarks, retaining 91.5\% on unseen instructions and 87.4\% on unseen ManiSkill3 geometry parameters. Under the anytime-success protocol of Table~\ref{tab:main}, they achieve 29.2\% zero-shot on held-out objects and tasks versus 17.8\% for $\pi_{0.5}$ (18.5\% versus 5.5\% on unseen tasks alone). Under the separate fixed-goal, final-state code-generation protocol, vision-based code generators still lead on static tasks, whereas written networks outperform the best of them by 33.0 and 30.3 points on dynamic and fine-grained manipulation, with held-out success scaling steadily with library size.
\end{itemize}

\section{Related Work}
\label{sec:related}

\paragraph{LLMs and VLM agents for robot programming and control.}
Code as Policies~\cite{liang2023code}, ProgPrompt~\cite{singh2023progprompt}, and VoxPoser~\cite{huang2023voxposer} prompt LLMs to compose perception and motion primitives into executable programs or 3D value maps, while constraint- and mark-based approaches invoke external motion optimizers~\cite{huang2024rekep,liu2024moka}.
More recent agentic frameworks iteratively rewrite code from observed failures~\cite{aor2026}, unify reasoning with evolvable coding policies~\cite{racap}, synthesize reward code for reinforcement learning~\cite{ma2024eureka}, or wrap VLMs inside verification-gated harnesses, perception-augmented toolkits, world-action rehearsal loops, and counterfactual skill coordinators~\cite{affordanceharness,roboharnessk1,worldactionagent,roboaware}.
Yet benchmarks across embodied domains show sharp bottlenecks: coding agents that excel on quasi-static tasks with privileged state drop steeply under visual perception or contact-rich dynamics~\cite{capx2026,faea2026}, high-precision assembly still relies on hand-crafted compliant primitives~\cite{genchip2024}, and frontier VLM agents struggle on precise, dynamic, long-horizon stateful, exploratory, or visually stressed scenes~\cite{astra2026robodojo,embodiedagentarena,worldlines,evoempirbench,puzzlemixescape2026,robostressbench}, mirroring broader challenges in LLM code dependency reasoning~\cite{dependeval} and visual context repair from execution video~\cite{ffr}.
Because program-generation systems inherit the limits of fixed primitives (and reward synthesis still requires per-task RL), \method keeps the single-query zero-shot interface while changing the output from a program to a closed-loop neural network.

\paragraph{Weight generation.}
Hypernetworks~\cite{ha2017hypernetworks} predict target parameters from conditioning inputs and have been applied to zero-shot transfer across reinforcement-learning dynamics~\cite{rezaei2023hypernetworks}, behavior-conditioned diffusion over policy weights~\cite{liang2024makeanagent}, and prompt-to-LoRA generation for language models~\cite{charakorn2025t2l,liang2025dnd}.
In robotic manipulation, recent hypernetworks map language embeddings to compact control networks~\cite{disc2026,tenet2026} or VLA adapters~\cite{wizard2026}.
\method differs in three respects: the VLM writes weights natively in its own autoregressive token stream rather than through a separate regression head; supervision comes from a closed-loop-verified multi-simulator library an order of magnitude larger; and we directly measure how out-of-task generalization scales with that library.
Closest in spirit is weight-space programming~\cite{wsp2026sparks}, where an untrained frontier model writes tiny state-based controllers as text; we train an open VLM to write vision-based manipulation policies.

\paragraph{Multi-task visuomotor policies and multimodal adaptation.}
Language-conditioned policies and VLA models~\cite{jang2021bcz,brohan2023rt1,brohan2023rt2,octo2024,kim2024openvla,black2024pi0}, often paired with action-chunking or diffusion heads~\cite{zhao2023act,chi2023diffusion}, pack all skills into a single monolithic network queried at every control step.
While in-context robot learning from demonstrations or human videos~\cite{iclsurvey,jevwam,li2026wam} and unified multi-view or multimodal representation studies~\cite{tuned,macsurvey} underscore the value of aligning heterogeneous visual and language signals in a shared space, stratified manipulation benchmarks consistently report steep drops when moving from seen skills and novel objects to unseen tasks~\cite{jiang2023vima,garcia2025gembench,zhou2025agnostos}.
We adopt the same stratified protocol and compare against a multi-task policy and fine-tuned VLA trained on identical data, but decouple slow multimodal task reasoning (one VLM pass per task) from fast closed-loop control (a small written network executed at control frequency).

\paragraph{Teacher--student distillation.}
Our expert factory builds on privileged teacher--student distillation~\cite{chen2020cheating,kumar2021rma}, training state-based experts with DAgger and PPO~\cite{ross2011dagger,schulman2017ppo} before distilling them into vision-based students, while our low-rank parameterization echoes LoRA~\cite{hu2022lora}.
Rather than distilling independent policies, our factory optimizes all vision students jointly inside one compact low-rank basis so that their weights occupy a single coordinate space suitable as autoregressive supervision targets.

\section{Method}
\label{sec:method}

\begin{figure}[t]
  \centering
  \fitwide{{\figfont\input{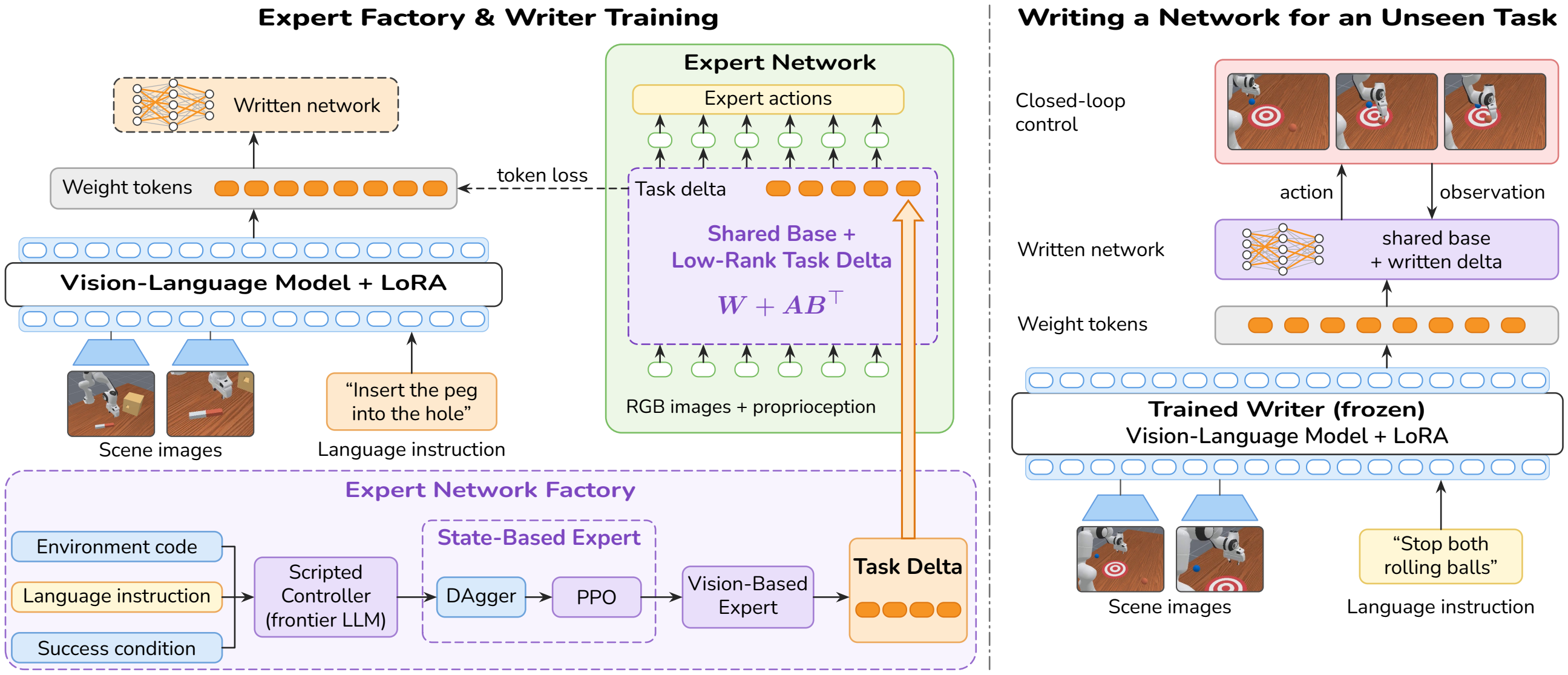}}}
  \caption{\textbf{Overview of \method.} \emph{Left: training.} The expert network factory (bottom) turns each simulated training task into expert networks: a scripted controller written by a frontier LLM is distilled into a state-based expert with DAgger, fine-tuned with PPO, and distilled into a vision-based expert. Every expert is parameterized in the writable format, a shared base plus a low-rank task delta. The writer, a vision-language model with LoRA, takes the language instruction and scene images and writes the network as a sequence of weight tokens; it is trained with a next-token loss on the tokens of the expert's task delta. \emph{Right: an unseen task.} The trained writer is queried once; the written weight tokens are decoded into a delta, which is added to the shared base, and the resulting network controls the robot in closed loop, mapping observations to actions at every step. All scenes are simulator frames.}
  \label{fig:overview}
\end{figure}

Figure~\ref{fig:overview} summarizes our framework.
We first formalize zero-shot network writing (Section~\ref{sec:setup}), then introduce the shared-basis writable policy format that makes policies compact and comparable across tasks (Section~\ref{sec:format}), the automated factory that produces aligned expert labels (Section~\ref{sec:factory}), the token-level VLM training recipe (Section~\ref{sec:writer}), and iterative revision from recorded failures (Section~\ref{sec:revise}).

\subsection{Problem setup}
\label{sec:setup}
A task $\tau$ is specified to the writer by $c_\tau=(\ell_\tau, I_\tau)$: a language instruction $\ell_\tau$ naming the robot, goal, and action space, together with two initial RGB scene images $I_\tau$ from the policy's cameras.
During execution, the policy observes only RGB images $x_t$ and proprioception $q_t$ at every control step and outputs an action $a_t$, with no access to object poses or privileged simulator state.
Given $c_\tau$, the writer $G_\psi$ generates task-specific weights $\hat\delta_\tau = G_\psi(c_\tau)$ once before the episode begins, and the resulting policy $\pi(a\mid x,q;\phi,\hat\delta_\tau)$ is deployed directly in closed loop.
On unseen tasks the writer receives no demonstrations, rewards, or environment interaction; we measure performance by closed-loop success rate in simulation.

\subsection{A writable policy format}
\label{sec:format}
Training a language model to emit raw policy weights directly fails for two reasons: standard visuomotor policies contain millions of parameters, and independently trained networks permute hidden units differently so identical behaviors correspond to unrelated weight vectors.
We resolve both issues by anchoring every policy to a shared visual encoder, a shared base MLP, and shared low-rank projections.

\paragraph{Shared visual encoder.}
Each RGB image is encoded by a frozen DINOv2 backbone~\cite{oquab2024dinov2}, and the resulting features are compressed by a PCA projection fitted once and held fixed.
We concatenate these visual features with proprioception, zero-pad to a common dimension across robot embodiments, and normalize using statistics shared across all tasks to obtain the policy input $z_t$.

\paragraph{Shared base, low-rank task delta.}
The control policy is a compact $L$-layer MLP whose weights combine a base $\phi=\{W_l,b_l\}_{l=1}^{L}$ shared across all tasks with a low-rank task-specific delta:
\begin{equation}
  h_{l} = \sigma\!\big( (W_l + A^{\tau}_{l}\,B_l^{\top})\,h_{l-1} + b_l + \gamma^{\tau}_{l} \big), \qquad h_0=z_t ,
  \label{eq:format}
\end{equation}
where $B_l$ has $r$ columns and is shared by all tasks, while task $\tau$ owns only the $r$-column matrices $A^\tau_l$ and bias offsets $\gamma^\tau_l$.
The resulting task delta $\delta_\tau=\{A^\tau_l,\gamma^\tau_l\}_{l=1}^{L}$ comprises only a few thousand parameters, a tiny fraction of an independent vision-based policy.
Because the encoder, base weights, and projections $B_l$ are shared, all task deltas live as coordinates in a single fixed basis: related manipulation skills occupy nearby regions in weight space, and each delta is short enough for autoregressive token generation.
Sharing $B_l$ is indispensable, since task-specific projections would reintroduce rotational ambiguity across tasks.

The rank $r$ trades delta sequence length against expressive capacity.
We select $r$ by fitting only the delta of a held-out task on that task's own data with all shared parameters frozen: higher rank improves unseen-skill fit at the cost of a longer token sequence.
This rank-selection study uses a base trained on a subset of ManiSkill3 tasks; it is distinct from the full-base Expert oracle of Table~\ref{tab:main} and the two settings are not directly comparable.
Full architecture sizes and hyperparameters are provided in Appendix~\ref{sec:supp_impl}.

\subsection{Expert network factory}
\label{sec:factory}
Supervising a network writer requires a large library of working networks already expressed in the shared coordinate system of Eq.~\eqref{eq:format}.
For each training task, our automatic factory constructs such experts in four stages (Figure~\ref{fig:overview}, bottom left).

\begin{wraptable}[11]{r}{0.51\linewidth}
  \vspace{-1pt}
  \centering\fontsize{7.6}{9.0}\selectfont
  \captionsetup{font=footnotesize,skip=4pt}
  \caption{\textbf{The expert library.} Every task has 30 variants, each with one state-based expert (\emph{State}) and one vision-based expert in the writable format (\emph{Vision}); all are evaluated in closed loop.}
  \label{tab:stats}
  \renewcommand{\arraystretch}{1.22}
  \setlength{\tabcolsep}{3.0pt}
  \begin{tabularx}{\linewidth}{Y rrrr}
  \toprule
  Simulator & Skills & Tasks & State & Vision \\
  \midrule
  ManiSkill3~\cite{tao2025maniskill3} & 12 & 73  & 2{,}190 & 2{,}190 \\
  Meta-World~\cite{yu2019metaworld}   & 8  & 50  & 1{,}500 & 1{,}500 \\
  RoboDojo~\cite{chen2026robodojo}    & 4  & 42  & 1{,}260 & 1{,}260 \\
  Isaac Lab~\cite{mittal2023orbit}    & 2  & 17  & 510     & 510 \\
  \midrule
  \rowcolor{kpale}\textbf{Total}      & \textbf{26} & \textbf{182} & \textbf{5{,}460} & \textbf{5{,}460} \\
  \bottomrule
\end{tabularx}

  \vspace{-6pt}
\end{wraptable}
\textbf{(1) Scripted controller.} A frontier LLM reads the task definition (environment code, language instruction, and success condition) and writes a scripted controller operating on privileged simulator state.
The script is rolled out in parallel environments, and the LLM refines it across several rounds using recorded failures.
This script need not be highly reliable: any non-zero success rate suffices to bootstrap downstream learning.

\textbf{(2) State-based policy.} The scripted controller is distilled into a state-based neural policy via DAgger~\cite{ross2011dagger}: the neural policy executes in the environment, the script relabels visited states, and the policy retrains on the aggregated data.

\textbf{(3) RL fine-tuning.} We next fine-tune the distilled policy with PPO~\cite{schulman2017ppo}.
To prevent early gradient updates from destabilizing the bootstrapped behavior, we first fit the critic on rollouts of the distilled policy with the actor frozen.
A state-based expert is retained only if its closed-loop success rate exceeds a verification threshold.

\textbf{(4) Vision-based expert in the writable format.} Finally, each verified state-based expert is distilled via DAgger into a visual policy observing only RGB images and proprioception.
Because independently distilled vision policies occupy incompatible weight spaces and post hoc low-rank compression breaks closed-loop control despite low action MSE (Section~\ref{sec:ablation}), we optimize the shared base $\phi$, projections $B$, and all task deltas $\{\delta_\tau\}$ \emph{jointly} on frozen visual features by regressing the state-based experts' actions:
\begin{equation}
  \min_{\phi,B,\{\delta_\tau\}} \sum_{\tau}\; \mathbb{E}_{(z,a^{\star})\sim\mathcal{D}_\tau} \big\| \pi(z;\phi,\delta_\tau) - a^{\star} \big\|^2 .
\end{equation}
We then run $R$ on-policy aggregation rounds in which the library policy $(\phi,\delta_\tau)$ rolls out in simulation, the state-based teacher relabels visited states into $\mathcal{D}_\tau$, and the joint fit is repeated.
Every resulting policy is verified in closed loop, entering the writer's training set only if $(\phi,\delta_\tau)$ itself clears the success threshold.

\paragraph{Task space and statistics.}
Each task spans five axes: \emph{simulator} (ManiSkill3~\cite{tao2025maniskill3}, Meta-World~\cite{yu2019metaworld}, RoboDojo~\cite{chen2026robodojo}, Isaac Lab~\cite{mittal2023orbit}), \emph{robot embodiment}, \emph{skill family} (push, pull, poke, pick, place, stack, insert, open/close, strike, roll, and others), \emph{object} (primitives and YCB objects~\cite{calli2015ycb}), and continuous \emph{geometry} parameters (object size, goal tolerance, and goal range).
Each task is instantiated in 30 object-and-geometry variants, producing one state-based and one vision-based expert per variant (30 of each per task).
We categorize each skill family as \emph{static}, \emph{dynamic} (the object moves under its own momentum or must be struck or intercepted), or \emph{fine-grained} (sub-centimeter tolerance or sustained contact).
Table~\ref{tab:stats} summarizes the library: 182 tasks in 26 skill families (112 static, 38 dynamic, and 32 fine-grained), totaling 5{,}460 state-based and 5{,}460 vision-based experts; the 4{,}890 vision-based experts from the 163 training tasks pass a closed-loop success threshold and serve as writer labels, while the 570 held-out-task experts are evaluated for the oracle without a selection threshold.
Every task instruction is paraphrased extensively, with held-out paraphrases reserved strictly for evaluation.

\subsection{Training a vision-language model to write}
\label{sec:writer}
\paragraph{Weights as tokens.}
To expose policy deltas to a standard language-modeling objective, we standardize each coordinate of $\delta_\tau$ using library-wide mean and standard deviation and quantize it into $K$ uniform bins, turning a delta into a fixed-order sequence of $D$ tokens $w_{1:D}$ (layer by layer, $A$ followed by $\gamma$).
We append $K$ dedicated weight tokens to the VLM vocabulary with their own input embeddings and output head, mirroring action tokenization in VLAs~\cite{brohan2023rt2,kim2024openvla} and time-series models~\cite{ansari2024chronos}.

\paragraph{Objective.}
Our writer is a Qwen3.5 VLM~\cite{qwen35} adapted with LoRA~\cite{hu2022lora}.
Conditioned on $c_\tau$, it minimizes standard next-token cross-entropy over the expert's weight tokens under teacher forcing:
\begin{equation}
  \mathcal{L}_{\text{token}} = -\sum_{\tau}\sum_{i=1}^{D} \lambda_i \log p_\psi\!\big(w^{\tau}_{i}\mid c_\tau,\tilde w^{\tau}_{<i}\big).
  \label{eq:write}
\end{equation}
Two training details prevent prompt collapse.
Because related tasks share long weight-token prefixes, clean teacher forcing encourages the writer to copy the prefix while ignoring the task specification; we therefore corrupt each prefix token to a random bin with probability $p$ ($\tilde w$ in Eq.~\eqref{eq:write}) and up-weight early token positions ($\lambda_i$ decays to $1$ over initial tokens).
With these two measures, greedy decoding from $c_\tau$ alone accurately reproduces the training experts using pure supervised token loss, with no simulator, reward, or reinforcement learning during writer training.

\paragraph{Inference.}
At deployment, the writer greedily decodes $D$ weight tokens once from $c_\tau$ and de-quantizes them into $\hat\delta_\tau$; the lightweight policy in Eq.~\eqref{eq:format} then executes at full control frequency without querying the VLM again during the episode.

\subsection{Revising a written network}
\label{sec:revise}
Although writing is one-shot by default, the same token interface naturally supports post-failure revision.
When a written network fails, we feed the writer its previously emitted weight tokens alongside a compact failure trace (key frames, executed actions, and outcome) and train it under the same next-token objective to emit the corrected expert's tokens.
Supervision pairs arise directly from the factory at zero extra simulation-design cost: rolling out degraded versions of each expert (perturbed deltas or miscalibrated action scales and offsets) supplies realistic failure records paired with the original verified expert as target.

\section{Experiments}
\label{sec:exp}

Our evaluation examines five questions: (1) how written networks perform across stratified generalization levels from seen tasks to unseen tasks (Section~\ref{sec:main}); (2) how network writing compares with LLM code generation and direct control across static, dynamic, and fine-grained tasks (Section~\ref{sec:code}); (3) how zero-shot generalization scales with the expert library and aids few-shot fine-tuning (Section~\ref{sec:scaling}); (4) which components of the policy format, factory, and writer drive performance (Section~\ref{sec:ablation}); and (5) whether the writer can revise failed networks from execution traces (Section~\ref{sec:exp_revise}).

\subsection{Setup}

\begin{table}[t]
  \centering
  \fontsize{7.6}{9.1}\selectfont
  \captionsetup{font=small,skip=4pt}
  \caption{\textbf{Three levels of generalization.} Closed-loop success rate (\%), 50 episodes per task. \emph{Seen tasks}: training tasks with training instructions (ManiSkill3 comprises 15 official and 52 custom tasks). \emph{In-task}: unseen instructions, geometry parameters, or objects of seen tasks. \emph{Out-of-task}: held-out tasks (Skills comprises 3 official and 3 custom dynamic tasks). \emph{Avg.}: mean over the four held-out splits (Objects, ML45 test, Skills, Open). Best result without test data in bold.}
  \label{tab:main}
  \renewcommand{\arraystretch}{1.07}
  \setlength{\tabcolsep}{1.9pt}
  \begin{tabularx}{\linewidth}{Y ccc ccc ccc c}
  \toprule
  & \multicolumn{3}{c}{Seen tasks} & \multicolumn{3}{c}{In-task generalization} & \multicolumn{3}{c}{Out-of-task generalization} & \\
  \cmidrule(lr){2-4}\cmidrule(lr){5-7}\cmidrule(lr){8-10}
  Method & Meta-World & ManiSkill3 & RoboDojo & Instr. & Params & Objects & ML45 test & Skills & Open & Avg. \\[-2pt]
  & {\scriptsize 45 tasks} & {\scriptsize 67 tasks} & {\scriptsize 34 tasks} & {\scriptsize all three} & {\scriptsize ManiSkill3} & {\scriptsize ManiSkill3} & {\scriptsize Meta-World} & {\scriptsize ManiSkill3} & {\scriptsize RoboDojo} & {\scriptsize held-out} \\
  \midrule
  \multicolumn{11}{l}{\textit{Oracle: fitted on the data of each test variant or task}} \\
  Expert                                   & 95.8 & 94.2 & 90.9 & 93.6 & 96.1 & 92.5 & 84.0 & 85.3 & 71.3 & 83.3 \\
  \midrule
  \multicolumn{11}{l}{\textit{Trained on the training tasks only}} \\
  Base policy                              & 15.3 & 39.0 & 6.4  & 20.2 & 36.2 & 21.5 & 9.6  & 1.0  & 0.4  & 8.1 \\
  Nearest expert                           & --   & --   & --   & 85.2 & 71.4 & 48.3 & 10.8 & 6.4  & 2.1  & 16.9 \\
  MT-Policy                                & 88.7 & 84.9 & 71.5 & 80.4 & 78.6 & 51.7 & 12.8 & 9.4  & 2.6  & 19.1 \\
  $\pi_{0.5}$~\cite{pi05}                  & 61.3 & 57.8 & 46.0 & 53.0 & 54.6 & 54.9 & 8.7  & 5.8  & 1.9  & 17.8 \\
  HyperZero~\cite{rezaei2023hypernetworks} & 84.1 & 79.5 & 64.8 & 74.2 & 70.3 & 50.1 & 10.7 & 8.4  & 2.6  & 18.0 \\
  T2L~\cite{charakorn2025t2l}              & 86.9 & 82.3 & 68.0 & 78.8 & 74.5 & 53.7 & 14.1 & 10.6 & 3.3  & 20.4 \\
  DISC~\cite{disc2026}                     & 91.4 & 86.0 & 72.6 & 81.8 & 79.8 & 56.9 & 16.7 & 13.4 & \textbf{4.2} & 22.8 \\
  \rowcolor{kpale}\mbox{\textbf{\method (Ours)}}  & \textbf{95.1} & \textbf{93.9} & \textbf{90.6} & \textbf{91.5} & \textbf{87.4} & \textbf{61.4} & \textbf{27.3} & \textbf{25.9} & 2.3 & \textbf{29.2} \\
  \bottomrule
\end{tabularx}

\end{table}

\paragraph{Three levels of generalization.}
Following stratified manipulation benchmarks~\cite{jiang2023vima,garcia2025gembench,zhou2025agnostos}, we evaluate jointly across Meta-World~\cite{yu2019metaworld}, ManiSkill3~\cite{tao2025maniskill3}, and RoboDojo~\cite{chen2026robodojo} at three levels (Table~\ref{tab:main}).
\emph{Seen tasks} comprise the 146 benchmark-evaluated training tasks: 45 ML45 Meta-World tasks, 67 ManiSkill3 tasks (15 official and 52 custom), and 34 RoboDojo tasks across Generalization, Memory, Precision, and Long-Horizon, evaluated with training instructions (17 Isaac Lab tasks aid training but are excluded from seen averages).
\emph{In-task generalization} tests unseen instances of trained skills: \emph{Instr.}\ uses held-out paraphrases on all seen tasks; \emph{Params} tests ManiSkill3 object sizes, goal ranges, and tolerances outside library ranges (Table~\ref{tab:geometry}); and \emph{Objects} holds out every fourth YCB object in single-object picking (20 objects), following~\cite{gu2023maniskill2}.
\emph{Out-of-task generalization} excludes the entire task from base and writer training so the written delta provides all task-specific information: \emph{ML45 test} holds out Meta-World's 5 test tasks; \emph{Skills} holds out three official ManiSkill3 tasks (\texttt{PokeCube}, \texttt{PullCubeTool}, \texttt{StackPyramid}) and three custom dynamic tasks (\texttt{StopTwoBalls}, \texttt{TossMovingBin}, \texttt{ReturnRollingBall}) related to training skills (Appendix~\ref{sec:supp_library}); and \emph{Open} holds out the 8 RoboDojo Open tasks.
All splits are fixed prior to training; the 39 held-out targets comprise 27 static (20 objects, 5 ML45, 2 Skills), 4 dynamic (3 Skills, 1 Open), and 8 fine-grained tasks (1 Skills, 7 Open).

\begin{wraptable}[18]{r}{0.52\linewidth}
  \vspace{-2pt}
  \centering\fontsize{7.5}{8.9}\selectfont
  \captionsetup{font=footnotesize,skip=4pt}
  \caption{\textbf{Code generation versus network writing} on 39 held-out targets (20 unseen objects, 19 unseen tasks). Success rate (\%) under a fixed-goal, final-state protocol, unlike Table~\ref{tab:main}; frontier LLM unless noted, averaged over 3 generations or training seeds. Best vision-only result in bold.}
  \label{tab:code}
  \renewcommand{\arraystretch}{1.27}
  \setlength{\tabcolsep}{3.0pt}
  \begin{tabularx}{\linewidth}{Y ccc c}
  \toprule
  Method & Static & Dyn. & Fine & Avg. \\
  \midrule
  \multicolumn{5}{l}{\textit{Code generation, privileged object poses}} \\
  CaP~\cite{liang2023code}                  & 81.6 & 8.2  & 11.3 & 59.7 \\
  \midrule
  \multicolumn{5}{l}{\textit{Code generation, visual observations only}} \\
  CaP~\cite{liang2023code} (Qwen3.5-9B)     & 30.9 & 1.8  & 2.3  & 22.0 \\
  CaP~\cite{liang2023code}                  & 48.6 & 4.3  & 5.1  & 35.1 \\
  AOR~\cite{aor2026}                        & \textbf{58.2} & 11.5 & 17.6 & \textbf{45.1} \\
  \midrule
  \multicolumn{5}{l}{\textit{Direct end-effector control, visual observations only}} \\
  Direct~\cite{astra2026robodojo}           & 35.5 & 3.0  & 3.0  & 25.5 \\
  \midrule
  \multicolumn{5}{l}{\textit{Network writing, visual observations only}} \\
  \rowcolor{kpale}\textbf{\method (Ours)}   & 41.8 & \textbf{44.5} & \textbf{47.9} & 43.3 \\
  \bottomrule
\end{tabularx}

  \vspace{-6pt}
\end{wraptable}
\paragraph{Protocol.}
For learned policies, we report closed-loop success rate (\%) over 50 evaluation episodes per task with unseen initial configurations, averaged across 3 training seeds.
Because LLM code generators have no training seed, we average three independent generations with distinct sampling seeds, each evaluated over 50 episodes.
Table~\ref{tab:main} follows an anytime-success protocol (counting success as soon as the condition holds) and draws a fresh object and goal on every Open episode; on Open, hypernetworks and nearest-expert retrieval are re-queried per episode instruction whereas \method is queried once from the first episode, and the Expert oracle uses one fixed object-and-goal draw per task.
In contrast, the code-generation comparison in Table~\ref{tab:code} and the AOR revision comparison in Section~\ref{sec:exp_revise} fix one goal instance per task and evaluate success at the final state.
All vision-based policies observe two RGB cameras and proprioception.

\paragraph{Baselines.}
\emph{Expert} fits a factory expert directly on the test variant or task with the shared base frozen, serving as an oracle upper bound and the only row using test data.
\emph{Base policy} executes the shared network with zero delta.
\emph{Nearest expert} retrieves the delta of the training task whose instruction is closest~\cite{wizard2026} (returning the expert itself on seen tasks).
\emph{MT-Policy} is a language-conditioned multi-task policy using the same visual encoder, training data, and action labels.
\emph{$\pi_{0.5}$}~\cite{pi05} is our primary VLA baseline, fine-tuned jointly on demonstrations from all training tasks and run purely from the instruction.
\emph{HyperZero}~\cite{rezaei2023hypernetworks}, \emph{T2L}~\cite{charakorn2025t2l}, and \emph{DISC}~\cite{disc2026} are instruction-conditioned hypernetworks trained on our expert library to regress the identical delta format.

\subsection{From seen tasks to unseen tasks}
\label{sec:main}

Table~\ref{tab:main} summarizes closed-loop performance across all three generalization tiers.

\emph{Seen tasks.}
Written networks closely match factory experts across the three seen-task benchmarks (93.2\% \vs 93.6\% unweighted benchmark mean, a 0.4-point gap), while MT-Policy trails by 11.5 points and fine-tuned $\pi_{0.5}$ reaches 55.0\%.

\emph{In-task generalization.}
Written policies degrade gently under novel phrasing and geometry, losing 1.7 points on unseen instructions and 6.5 on unseen geometry parameters.
Novel YCB objects prove harder (61.4\% \vs 92.5\% for task-fitted experts), though the zero-delta base policy already solves 21.5\% and methods cluster more tightly; DISC is the closest baseline, trailing \method by 4.5 points on unseen objects and by 9.7 and 7.6 points on instructions and geometry parameters.

\emph{Out-of-task generalization.}
When the task itself is held out, every method drops substantially, consistent with prior VLA evaluations~\cite{garcia2025gembench,zhou2025agnostos}.
Still, \method reaches 27.3\% on ML45 test tasks (1.6$\times$ DISC at 16.7\%) and 25.9\% on unseen ManiSkill3 skills, below task-fitted experts (84.0\% and 85.3\%); breaking Skills by source, \method scores 8.2\% \vs 8.7\% for DISC on the three official skills and 43.6\% \vs 18.2\% on the three custom dynamic skills.
Under the anytime-success protocol of Table~\ref{tab:main} with per-episode object and goal redraws, RoboDojo Open remains largely unsolved: \method succeeds on 2.3\% of episodes (28 of 1{,}200), no learned baseline exceeds 5\%, whereas the Expert oracle evaluated on each task's fixed draw attains 71.3\%.
Averaged across all four held-out splits, \method achieves 29.2\% compared with 17.8\% for $\pi_{0.5}$, 22.8\% for DISC, and 16.9\% for nearest-expert retrieval; averaging only the three out-of-task splits gives 18.5\% for \method, 5.5\% for $\pi_{0.5}$, and 11.4\% for DISC.

\needspace{5\baselineskip}
\subsection{Writing networks versus writing code}
\label{sec:code}

\paragraph{Code-generation baselines.}
Following CaP-X~\cite{capx2026}, we evaluate Code as Policies (CaP)~\cite{liang2023code} both with privileged ground-truth object poses (unavailable to any vision-based policy) and from the same RGB observations via open-vocabulary detection and segmentation, invoking the generic primitives of~\cite{huang2023voxposer} (\texttt{move\_to\_pos}, \texttt{rotate\_by\_quat}, \texttt{set\_vel}, \texttt{open/close\_gripper}).
AOR~\cite{aor2026} additionally rewrites its program from failure key frames for up to 20 trials, while Direct~\cite{astra2026robodojo} queries the LLM to command the end effector at every step.

\paragraph{Results.}
Table~\ref{tab:code} reveals a clear division of strengths by task dynamics.
On static manipulation, code remains the stronger zero-shot interface: CaP reaches 81.6\% with privileged poses and 48.6\% from vision, and AOR reaches 58.2\%, compared with 41.8\% for \method.
On dynamic and fine-grained manipulation, however, the advantage reverses sharply.
No code-generation baseline exceeds 18\% even with privileged object poses, because open-loop scripts plan toward stale object states and discrete primitives struggle with sub-centimeter contact tolerances~\cite{genchip2024}.
Because written networks react to RGB observations at every control step, \method achieves 44.5\% on dynamic tasks and 47.9\% on fine-grained tasks, outperforming the best vision-based code generator by 33.0 and 30.3 points.
\method takes 93\,s to write 9{,}342 tokens once per task and then runs at 16\,ms per step (60\,Hz), whereas Direct takes 2.4\,s per step (0.4\,Hz) and CaP/AOR execute primitives at 20\,Hz without closed-loop image feedback (Table~\ref{tab:timing}, Appendix~\ref{sec:supp_baselines}).

\subsection{Scaling and few-shot adaptation}
\label{sec:scaling}

\begin{figure}[t]
  \centering
  {\sffamily
\pgfplotsset{sc/.style={
    width=0.482\linewidth,
    height=7.05cm,
    tick label style={font=\scriptsize\sffamily},
    label style={font=\footnotesize\sffamily\fontseries{sb}\selectfont},
    axis lines*=left,
    ymajorgrids,
    grid style={black!10},
    axis line style={black!65},
    tick style={black!65},
    ymin=0,
    legend style={font=\scriptsize\sffamily, draw=none, fill=white, fill opacity=0.85, text opacity=1, legend cell align=left, row sep=-1pt, inner sep=2pt},
    title style={font=\small\sffamily, yshift=-3pt}
}}
\begin{tikzpicture}[baseline]
  \begin{axis}[sc, xmode=log, log basis x=2, xtick={341,683,1365,2730,5460}, xticklabels={340,680,1.4k,2.7k,5.5k},
      xmin=280, xmax=6700,
      ymax=40, ytick={0,10,20,30,40},
      xlabel={Library size},
      ylabel={Avg. success (\%)},
      title={\figsubhead{(a) Held-out generalization\strut}},
      legend pos=north west]
    \addplot[oursblue, mark=*, mark size=1.8pt, line width=1.25pt]            coordinates {(341,8.9) (683,12.7) (1365,18.6) (2730,23.6) (5460,29.2)};
    \addplot[warm, mark=square*, mark size=1.6pt, line width=1.1pt]          coordinates {(341,8.7) (683,10.5) (1365,14.4) (2730,18.6) (5460,22.9)};
    \addplot[black!55, mark=triangle*, mark size=1.9pt, line width=1.05pt]   coordinates {(341,8.5) (683,10.2) (1365,13.2) (2730,16.6) (5460,19.6)};
    \addplot[black!35, mark=o, mark size=1.6pt, line width=1.0pt, dashed]    coordinates {(341,8.4) (683,9.8) (1365,12.1) (2730,14.8) (5460,17.3)};
    \legend{\textbf{\method}, DISC, MT-Policy, Nearest expert}
  \end{axis}
\end{tikzpicture}\hfill%
\begin{tikzpicture}[baseline]
  \begin{axis}[sc, xtick={0,1,2,3,4}, xticklabels={0,1,5,10,25},
      xmin=-0.25, xmax=4.25,
      xlabel={\# demonstrations},
      ylabel={Success (\%)},
      ymax=100, ytick={0,25,50,75,100},
      title={\figsubhead{(b) Few-shot fine-tuning of the delta\strut}},
      legend pos=south east]
    \addplot[oursblue, mark=*, mark size=1.8pt, line width=1.25pt]          coordinates {(0,25.9) (1,48.4) (2,80.2) (3,84.0) (4,86.1)};
    \addplot[black!55, mark=triangle*, mark size=1.9pt, line width=1.05pt]  coordinates {(0,0.9) (1,11.2) (2,38.4) (3,61.7) (4,80.4)};
    \addplot[black!35, mark=o, mark size=1.6pt, line width=1.0pt, dashed]   coordinates {(0,1.0) (1,9.8) (2,35.1) (3,58.9) (4,79.6)};
    \legend{\textbf{from written $\hat\delta$}, from mean delta, from zero}
  \end{axis}
\end{tikzpicture}%
}
  \caption{\textbf{(a) Writing scales with the number of expert networks}: success rate averaged over Objects, ML45 Test, Skills, and Open when the base and the writer are trained on subsets of the library. \textbf{(b) Few-shot fine-tuning of the delta} on demonstrations of the unseen task (ManiSkill3 unseen skills), from three initializations.}
  \label{fig:scaling}
\end{figure}
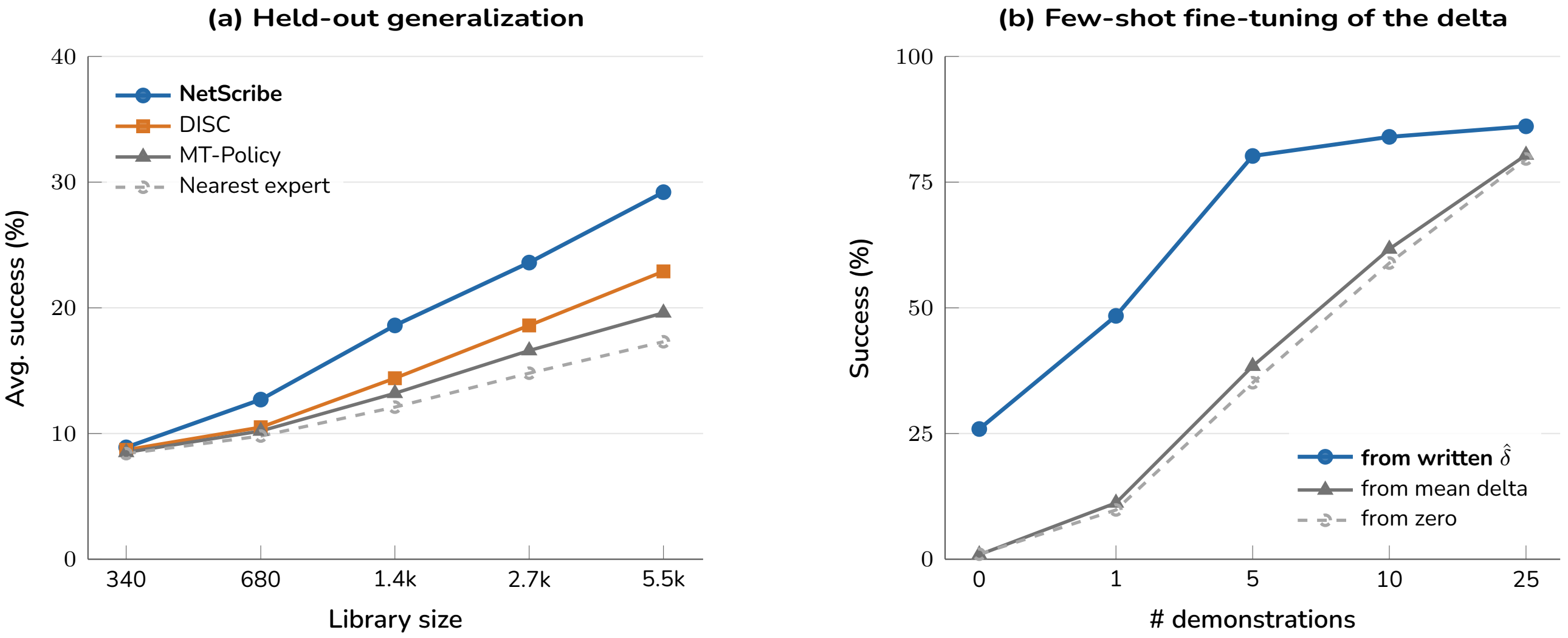

To test whether network writing benefits from larger expert libraries, we retrain both the shared base and the writer on random subsets of the library (Figure~\ref{fig:scaling}a).
Average held-out success climbs by roughly 5 points for every doubling of the library without saturating at the full 5.5k library, outpacing DISC and MT-Policy (+3 points per doubling).
At the smallest subset (341 experts), no method improves over the base policy by more than 1 point, consistent with earlier hypernetwork studies on tens of tasks that reported seen-task performance only~\cite{disc2026,tenet2026}.
Skill diversity matters far more than sheer count: adding 256 more geometry variants of already-seen skills yields only 2.1 points, whereas adding 32 experts from new skill families yields 9.4 points.

Even when a few demonstrations of an unseen task are available, the written delta serves as a strong warm start (Figure~\ref{fig:scaling}b): fine-tuning from $\hat\delta$ reaches 80.2\% with just 5 demonstrations, matching the 79.6\% that zero-delta initialization requires 25 demonstrations to achieve.

\needspace{8\baselineskip}
\subsection{Ablations}
\label{sec:ablation}

\begin{table}[t]
  \centering
  \begin{minipage}[t]{0.505\linewidth}
    \vspace{0pt}
    \centering\fontsize{7.8}{9.2}\selectfont
    \captionsetup{font=footnotesize,skip=4pt}
    \caption{\textbf{Ablation of the expert network factory.} Success rate (\%) by category over the 182 library tasks (112 static, 38 dynamic, 32 fine-grained) across stages and component removals.}
    \label{tab:factory}
    \renewcommand{\arraystretch}{1.455}
    \setlength{\tabcolsep}{3.8pt}
    \begin{tabularx}{\linewidth}{Y ccc c}
  \toprule
  Stage / Variant & Static & Dyn. & Fine & All \\
  \midrule
  \multicolumn{5}{l}{\textit{Stages of the factory}} \\
  Scripted controller (LLM)                  & 70.5 & 37.0 & 28.4 & 56.1 \\
  + DAgger (state-based)                     & 68.9 & 38.6 & 27.1 & 55.2 \\
  + PPO (state-based expert)                 & 98.4 & 95.6 & 93.1 & 96.9 \\
  \rowcolor{kpale}\textbf{+ vision-based expert} & \textbf{95.7} & \textbf{91.2} & \textbf{88.7} & \textbf{93.5} \\
  \midrule
  \multicolumn{5}{l}{\textit{Final expert, one component removed}} \\
  w/o script (PPO from scratch)              & 81.2 & 36.4 & 19.8 & 61.1 \\
  w/o script refinement                      & 92.0 & 71.3 & 60.5 & 82.1 \\
  w/o critic warm-up                         & 93.1 & 78.2 & 70.6 & 86.0 \\
  \bottomrule
\end{tabularx}

  \end{minipage}\hfill
  \begin{minipage}[t]{0.465\linewidth}
    \vspace{0pt}
    \centering\fontsize{7.5}{8.8}\selectfont
    \captionsetup{font=footnotesize,skip=4pt}
    \caption{\textbf{Ablation of the writer} on ManiSkill3: seen tasks, unseen objects (in-task), and unseen skills (out-of-task). Success rate (\%); $r$: delta rank, $K$: bin count.}
    \label{tab:writer}
    \renewcommand{\arraystretch}{1.02}
    \setlength{\tabcolsep}{3.8pt}
    \begin{tabularx}{\linewidth}{Y ccc}
  \toprule
  Writer & Seen & Objects & Skills \\
  \midrule
  \rowcolor{kpale}\textbf{\method (full)}    & \textbf{93.9} & \textbf{61.4} & \textbf{25.9} \\
  \specialrule{0.35pt}{1.4pt}{1.4pt}
  w/o scene images                           & 90.2 & 52.5 & 15.0 \\
  w/o instruction paraphrases                & 93.4 & 56.1 & 20.3 \\
  \specialrule{0.35pt}{1.4pt}{1.4pt}
  w/o prefix corruption                      & 31.5 & 22.4 & 1.6 \\
  w/o early-position weighting               & 91.8 & 58.3 & 22.7 \\
  Regression head, no tokens                 & 80.4 & 45.0 & 8.4 \\
  \specialrule{0.35pt}{1.4pt}{1.4pt}
  Rank $r/8$                                 & 77.6 & 49.8 & 14.9 \\
  Rank $r/2$                                 & 90.5 & 58.2 & 22.4 \\
  $K/4$ bins                                 & 91.0 & 57.6 & 23.0 \\
  $4K$ bins                                  & 93.2 & 60.4 & 24.9 \\
  \specialrule{0.35pt}{1.4pt}{1.4pt}
  Writer with 0.8B parameters                & 85.3 & 49.6 & 11.2 \\
  Writer with 4B parameters                  & 92.1 & 57.9 & 20.6 \\
  9B, no pre-training                        & 71.2 & 31.0 & 3.9 \\
  \bottomrule
\end{tabularx}

  \end{minipage}
\end{table}

\paragraph{Policy format.}
Our policy-format study quantifies the capacity cost of compressing each task into a rank-1 delta of 2{,}104 parameters on a 45-task ManiSkill3 subset, evaluated over 64 episodes per task (28-dimensional 4-step action chunks; rank-8 results in Appendix~\ref{sec:supp_further}).
The shared base policy alone solves 41.2\% of episodes; post-hoc compression of independently trained policies collapses to 23.8\% in closed loop despite preserving low action error, whereas a jointly fitted delta reaches 72.2\%, and one and two on-policy DAgger rounds lift performance to 76.6\% and 78.1\%, against 97.7\% for an unconstrained independent vision-based policy with 930k task-specific parameters.
Imposing the shared basis jointly during training is therefore essential so the base absorbs common kinematics while deltas steer task-specific visual feedback.

\paragraph{Factory.}
Table~\ref{tab:factory} tracks reliability across the four factory stages.
LLM-written scripts average 56.1\% success and fall below 40\% on dynamic and fine-grained tasks; DAgger transfers this policy to a neural network without improving it (55.2\%), PPO boosts state-based experts to 96.9\%, and joint vision distillation retains 93.5\%.
Removing the LLM script (PPO from scratch) still solves static tasks (81.2\%) but fails on dynamic (36.4\%) and fine-grained (19.8\%) skills where sparse exploration rarely discovers a first success; script refinement and critic warm-up similarly prove essential on these two categories.

\paragraph{Writer.}
Table~\ref{tab:writer} isolates each component of the VLM writer.
Omitting prefix corruption causes severe exposure bias: training loss approaches zero while the model ignores its prompt and drops to 31.5\% even on seen tasks, whereas removing early-position weighting costs 3.2 points on unseen skills (22.7\%).
Scene images and instruction paraphrases contribute modestly on seen tasks but strongly on unseen skills ($-$10.9 and $-$5.6 points).
Discrete token prediction outperforms direct linear regression by $+$16.4 and $+$17.5 points on unseen objects and skills, because valid deltas for a given instruction are multi-modal and poorly captured by a regression mean.
Reducing rank to $r/8$ loses 16.3 points on seen tasks (and halving to $r/2$ drops unseen skills to 22.4\%), whereas quantization resolution stays insensitive between $K/4$ and $4K$ bins.
Finally, out-of-task generalization relies heavily on backbone scale and pre-training: a 0.8B writer or an unpretrained 9B model still fits seen tasks (85.3\%, 71.2\%) but collapses on unseen skills (11.2\%, 3.9\%).

\subsection{Revising a written network}
\label{sec:exp_revise}

We evaluate failure-driven revision under the fixed-goal, final-state protocol of Table~\ref{tab:code} on the five unseen ManiSkill3 skills whose initial zero-shot policy succeeds below 50\% (the sixth unseen skill, \texttt{StopTwoBalls}, already reaches 68.7\% and is excluded; full protocol in Appendix~\ref{sec:supp_revision}).
Each revision conditions the writer on a single failed episode.
One revision lifts \method from 16.3\% to 41.6\%, and three revisions reach 52.9\%, more than doubling the gain achieved by AOR when rewriting its program from the same failure evidence (12.0\% to 27.9\% after three revisions).
Because recorded rollouts expose continuous timing, contact, and gain errors that discrete program edits struggle to patch, modifying the delta directly yields much sharper recovery.
Under actuator miscalibration (where the arm executes $g\,a+c$ instead of the commanded action $a$), a single revision recovers success from 4.3\% to 45.0\%, and three revisions reach 48.1\%.

\needspace{6\baselineskip}
\section{Conclusion}
\label{sec:conclusion}

We investigated whether a vision-language model can bypass the trade-off between open-loop LLM robot programming and narrow visuomotor policy learning by writing robot skills in their native representation: neural network weights.
\method realizes this idea through three tightly coupled components: a shared-basis writable policy format that reduces every manipulation skill to a compact low-rank delta in one aligned coordinate system, an automated expert network factory that turns LLM-written privileged scripts into 5.5k closed-loop-verified vision experts across four simulators, and a VLM fine-tuned with standard next-token prediction to emit task-specific weight tokens directly from a language instruction and initial scene images.
By querying the large model once per task and executing a lightweight written MLP at full control frequency, \method decouples slow multimodal task understanding from fast reactive visual feedback, treating compact neural parameters as a generative output language that bridges high-level semantics and low-level control.

Across Meta-World, ManiSkill3, and RoboDojo, written networks nearly match task-fitted factory experts on seen tasks (93.2\% \vs 93.6\%) while substantially outperforming fine-tuned $\pi_{0.5}$, multi-task policies, and instruction-conditioned hypernetworks on held-out objects and unseen skills under the anytime-success protocol (29.2\% \vs 17.8\% overall, and 18.5\% \vs 5.5\% on unseen tasks alone).
Under the separate fixed-goal, final-state code-generation protocol, network writing complements program synthesis directly: whereas LLM code generators remain stronger on quasi-static pick-and-place, written networks lead by over 30 points precisely where open-loop primitives break down, on dynamic interception and fine-grained contact-rich manipulation.
Moreover, the same discrete weight-token interface turns a deployed policy into an editable artifact at test time: conditioning on a single failed rollout lifts unseen-skill success from 16.3\% to 41.6\% (reaching 52.9\% after three revisions) and recovers from severe actuator miscalibration (4.3\% to 48.1\%), while few-shot fine-tuning of a written delta matches 25-demonstration scratch training with just 5 demonstrations.
Most importantly, held-out generalization improves steadily with both the scale and skill diversity of the training library without saturating at the full 5.5k library, reframing zero-shot robotic generalization as the scalable production of verified neural skills.

\paragraph{Limitations and future directions.}
Three limitations point to concrete next steps.
First, because the written delta modulates a small MLP on top of frozen DINOv2 visual features, skills that rely on fine high-frequency visual cues beyond those features (such as wrist-camera grasping of very small or closely occluded parts) are represented less faithfully than by end-to-end visuomotor encoders; extending the writable format to lightweight visual adapters and richer multi-view tokenizers is a natural next step.
Second, all evaluations in this work are conducted in simulation, leaving sim-to-real transfer of written policies, robustness to real camera latency and sensor noise, and real-world closed-loop failure revision as essential validation.
Third, tasks far outside the skill families covered by the training library remain difficult for one-shot weight writing, as reflected on RoboDojo Open; although iterative failure revision narrows this gap, closing it will require scaling automated expert factories to broader embodiments, richer contact dynamics, and more diverse cross-domain skill libraries.

More broadly, our results demonstrate that foundation models need not choose between slow step-by-step action querying and brittle open-loop code generation.
By compiling semantic intent directly into compact, editable policy weights, \method establishes a scalable interface between high-level multimodal reasoning and fast closed-loop motor execution, pointing toward generalist robotic systems whose skills can be generated, verified, and refined on demand across diverse manipulation tasks.

\FloatBarrier
\bibliographystyle{assets/plainnat}
\bibliography{main}

\clearpage
\appendix
\setcounter{table}{0}
\setcounter{figure}{0}
\renewcommand{\thesection}{\Alph{section}}
\renewcommand{\thetable}{S\arabic{table}}
\renewcommand{\thefigure}{S\arabic{figure}}
\renewcommand{\theHsection}{A\arabic{section}}
\renewcommand{\theHtable}{S\arabic{table}}
\renewcommand{\theHfigure}{S\arabic{figure}}

\suppbanner

\section{Overview}
\label{sec:supp_overview}
This supplementary appendix accompanies the main paper; appendix sections are lettered (\ref{sec:supp_overview}--\ref{sec:supp_release}) and appendix tables and figures carry the prefix S. It contains:
\begin{itemize}
  \item Appendix~\ref{sec:supp_impl}: architecture sizes and hyperparameters of the policy format, weight tokens, writer, and factory referenced in Section~\ref{sec:method};
  \item Appendix~\ref{sec:supp_library}: the complete list of 26 skill families and 182 tasks of the expert library and exact definitions of every evaluation split;
  \item Appendix~\ref{sec:supp_baselines}: baseline training and evaluation details, the fixed-goal final-state code-generation protocol (Table~\ref{tab:code}), and runtime timings (Section~\ref{sec:code});
  \item Appendix~\ref{sec:supp_results}: evaluation episode counts and failure-mode analysis on out-of-task splits;
  \item Appendix~\ref{sec:supp_deltas}: cosine similarity between written and fitted oracle deltas on the held-out tasks;
  \item Appendix~\ref{sec:supp_revision}: complete protocol and extended diagnostics for failure-driven revision (Section~\ref{sec:exp_revise});
  \item Appendix~\ref{sec:supp_heldout}: rollout frames of six held-out tasks across ManiSkill3 and Meta-World;
  \item Appendix~\ref{sec:supp_further}: further experiments on held-out skill families, $\pi_{0.5}$ demonstration scaling, rank-8 policy-format ablation, and cross-seed variance;
  \item Appendix~\ref{sec:supp_related}: further related work;
  \item Appendix~\ref{sec:supp_release}: parameter and token accounting, video provenance, and our open-source release plan; and
  \item the ancillary video \texttt{netscribe\_supp\_video.mp4} (2 min 55 s, narrated): motivation and method overview followed by closed-loop executions across ManiSkill3, Meta-World, RoboDojo, and Isaac Lab controlled by policies whose task deltas were written token by token by the Qwen3.5-9B writer.
\end{itemize}

\section{Implementation details}
\label{sec:supp_impl}
Section~\ref{sec:method} refers to this appendix for all architecture sizes and hyperparameters; Table~\ref{tab:hyperparameters} summarizes every component.

\paragraph{Policy format.}
Each RGB image is resized to $224\times224$ and encoded by a frozen DINOv2 ViT-B/14~\cite{oquab2024dinov2}. For each camera, the class token and patch features average-pooled over a $2\times2$ grid are retained; features from all cameras are concatenated and compressed to 256 dimensions by a PCA fitted once on 20k frames of training tasks and then frozen. Proprioception (joint positions, velocities, and gripper state) is zero-padded to 64 dimensions, yielding a unified 320-dimensional policy input $z_t$ across all embodiments. The shared base network is an MLP with two hidden layers of 512 units and 14 outputs; RoboDojo's two arms (six motion dimensions plus gripper each) use all 14 coordinates, while embodiments with smaller action spaces use a prefix of the output. Table~\ref{tab:param_count} details the parameter counts: the shared network has 0.44M parameters including the projections $B_l$, and each written task delta has 9{,}342 parameters, corresponding to 1.0\% of the 930k task-specific parameters of an independent vision-based policy (Section~\ref{sec:ablation}). Evaluating the MLP takes 0.2\,ms; including the visual encoder, one closed-loop control step takes 16\,ms.

\paragraph{Rank.}
Rank selection uses an oracle study without a writer (Table~\ref{tab:rank}): with a 14-output base trained on a subset of ManiSkill3 tasks, all shared parameters are frozen and only the delta of an unseen variant or task is fitted on its own data. For unseen geometry parameters, rank $r=1$ already suffices; for unseen objects, gains saturate around $r=4$; for an unseen skill (\texttt{PokeCube}), accuracy continues climbing through $r=8$ (30.3\%, 45.7\%, 63.9\%). Both the expert library and the writer therefore use $r=8$. In the policy-format study of Section~\ref{sec:ablation}, policies output chunks of four 7-dimensional actions (28 outputs), so a rank-1 delta contains $2\times(512+512+28)=2{,}104$ parameters (and 9{,}468 parameters at $r=8$; Appendix~\ref{sec:supp_further}).

\begin{table}[t]
  \centering
  \begin{minipage}[t]{0.545\linewidth}
    \vspace{0pt}
    \centering\fontsize{7.4}{8.7}\selectfont
    \captionsetup{font=footnotesize,skip=4pt}
    \caption{\textbf{Parameter count of the writable format} (Eq.~\eqref{eq:format}). $A_l^\tau$ has one row per output and $B_l$ one per input; a rank-$r$ delta has $(r+1)\times1{,}038$ parameters.}
    \label{tab:param_count}
    \renewcommand{\arraystretch}{1.01}
    \setlength{\tabcolsep}{2.8pt}
    \begin{tabularx}{\linewidth}{Y r r r r}
      \toprule
      Component & L1 & L2 & L3 & Total \\
       & {\scriptsize$320\!\to\!512$} & {\scriptsize$512\!\to\!512$} & {\scriptsize$512\!\to\!14$} & \\
      \midrule
      \multicolumn{5}{l}{\emph{Shared by all tasks}} \\
      Base $W_l,b_l$ & 164{,}352 & 262{,}656 & 7{,}182 & 434{,}190 \\
      Projections $B_l$ ($r\!=\!8$) & 2{,}560 & 4{,}096 & 4{,}096 & 10{,}752 \\
      \midrule
      \multicolumn{5}{l}{\emph{Written per task (delta $\delta_\tau$)}} \\
      $A_l^\tau$ ($r\!=\!8$) & 4{,}096 & 4{,}096 & 112 & 8{,}304 \\
      Bias offsets $\gamma_l^\tau$ & 512 & 512 & 14 & 1{,}038 \\
      \midrule
      \rowcolor{kpale}\textbf{Delta ($r\!=\!1\,/\,4\,/\,8$)} & \multicolumn{4}{r}{2{,}076 \,/\, 5{,}190 \,/\, \textbf{9{,}342}} \\
      \bottomrule
    \end{tabularx}
  \end{minipage}\hfill
  \begin{minipage}[t]{0.425\linewidth}
    \vspace{0pt}
    \centering\fontsize{7.4}{8.7}\selectfont
    \captionsetup{font=footnotesize,skip=4pt}
    \caption{\textbf{Choice of the rank.} Success rate (\%) on ManiSkill3 fitting only the delta with shared base frozen (14-output subset base).}
    \label{tab:rank}
    \renewcommand{\arraystretch}{2.22}
    \setlength{\tabcolsep}{2.8pt}
    \begin{tabularx}{\linewidth}{Y r r r r}
      \toprule
      Rank & \#Params & Params & Objects & Skill \\[-6pt]
       & {\scriptsize(14-out)} & {\scriptsize(geom.)} & {\scriptsize(YCB)} & {\scriptsize(poke)} \\
      \midrule
      $r=1$ & 2{,}076 & 97.2 & 53.0 & 30.3 \\
      $r=4$ & 5{,}190 & 97.3 & 74.9 & 45.7 \\
      \rowcolor{kpale}\textbf{$r=8$} & \textbf{9{,}342} & \textbf{97.5} & \textbf{76.2} & \textbf{63.9} \\
      \bottomrule
    \end{tabularx}
  \end{minipage}
\end{table}

\begin{table}[t]
  \centering
  \footnotesize
  \captionsetup{font=small,skip=5pt}
  \caption{\textbf{Hyperparameters} of the writable policy format, weight tokenization, VLM writer, and expert network factory.}
  \label{tab:hyperparameters}
  \renewcommand{\arraystretch}{1.09}
  \setlength{\tabcolsep}{6pt}
  \begin{tabularx}{\linewidth}{L{0.26\linewidth} Y}
    \toprule
    Component / Parameter & Value \\
    \midrule
    \rowcolor{kpale}\multicolumn{2}{l}{\textbf{Policy format}} \\
    Visual encoder & DINOv2 ViT-B/14~\cite{oquab2024dinov2}, frozen, $224\times224$ \\
    Per-camera pooling & Class token + $2\times2$ average-pooled patch grid \\
    Visual feature compression & PCA to 256 dims, fitted on 20k training frames \\
    Proprioception & Zero-padded to 64 dims ($z_t \in \mathbb{R}^{320}$) \\
    Base network & MLP, hidden 512, 512; 14 outputs (434{,}190 params) \\
    Rank / delta size & $r=8$ / 9{,}342 parameters \\
    \midrule
    \rowcolor{kpale}\multicolumn{2}{l}{\textbf{Weight tokens}} \\
    Quantization bins $K$ & 256 uniform bins, standardized and clipped at $\pm3\sigma$ \\
    Sequence length $D$ & 9{,}342 tokens (layer by layer, $A_l^\tau$ then $\gamma_l^\tau$) \\
    Prefix corruption $p$ & 0.3 (uniform random bin replacement during teacher forcing) \\
    Position weight $\lambda_i$ & 4 for $i\leq64$, decaying linearly to 1 at $i=512$ \\
    \midrule
    \rowcolor{kpale}\multicolumn{2}{l}{\textbf{VLM writer}} \\
    Backbone & Qwen3.5-9B~\cite{qwen35}, vision tower frozen \\
    LoRA adaptation & Rank 32, $\alpha=64$, all linear layers of the language model \\
    Optimizer & AdamW, lr $1\times10^{-4}$, cosine schedule, 3\% warm-up \\
    Batch size / epochs & 32 / 3 epochs over (expert, paraphrase) pairs (5.5k updates, 31\,h) \\
    Paraphrases per task & 12 training, 4 held out for \emph{Instr.} \\
    Scene images & 1--3 initial camera frames per prompt, 448\,px \\
    \midrule
    \rowcolor{kpale}\multicolumn{2}{l}{\textbf{Expert network factory}} \\
    Script refinement & Up to 5 rounds, 24 parallel rollouts per round (Claude Opus) \\
    State-based policy & MLP, 4 layers of 1{,}024 units \\
    DAgger & Up to 14 rounds, expert probability $\beta_k$ starting at 0.8 \\
    PPO & 2{,}048 parallel envs, lr $5\times10^{-5}$, $\gamma=0.99$, GAE $\lambda=0.95$, init.\ std 0.03 \\
    Critic warm-up / PPO budget & 20 iterations (actor frozen) / up to $4\times10^7$ steps \\
    Verification thresholds & State $\geq 90\%$, vision $\geq 80\%$ over 64 episodes \\
    Joint vision distillation & 2 on-policy aggregation rounds \\
    \bottomrule
  \end{tabularx}
\end{table}

\paragraph{Weight tokens.}
Each coordinate of a delta is standardized using its library-wide mean and standard deviation, clipped at $\pm3\sigma$, and quantized into $K=256$ uniform bins. These $K$ bins form dedicated vocabulary tokens with their own input embeddings and output head; logits are restricted to these $K$ tokens while generating a delta. A delta is serialized into $D=9{,}342$ tokens in a fixed order: layer by layer, rows of $A_l^\tau$ first and $\gamma_l^\tau$ last. Including the instruction and up to three scene images, each training sequence contains roughly 10.4k tokens. During teacher forcing, each prefix token is corrupted to a uniformly random bin with probability $p=0.3$, and the position weight $\lambda_i$ in Eq.~\eqref{eq:write} equals 4 for the first 64 positions before decaying linearly to 1 at position 512.

\paragraph{Writer.}
The writer is Qwen3.5-9B~\cite{qwen35} with rank-32 LoRA~\cite{hu2022lora} on all linear layers of the language model and a frozen vision tower. Removing the 19 held-out tasks from the 182-task library leaves 163 training tasks and 4{,}890 vision-based experts (including the 17 Isaac Lab tasks used for training only). Each training example pairs an expert's delta with one of its 12 training instruction paraphrases and initial scene images from its variant. Training runs for 3 epochs over all (expert, paraphrase) pairs with AdamW (learning rate $1\times10^{-4}$, cosine decay, batch size 32), totaling 5.5k gradient updates over 31\,h. The 0.8B and 4B writers in Table~\ref{tab:writer} follow the identical recipe; the unpretrained 9B baseline initializes all weights randomly and trains full parameters.

\paragraph{Factory.}
The scripted controller is authored by a frontier LLM (Claude Opus) from the task definition; each revision rolls out 24 times and receives the success rate plus failed state traces for up to 5 rounds. The state-based student is a 4-layer, 1{,}024-unit MLP trained with up to 14 DAgger~\cite{ross2011dagger} rounds (expert action probability $\beta_k$ starting at 0.8) and fine-tuned with PPO~\cite{schulman2017ppo} across 2{,}048 parallel environments after 20 critic warm-up iterations. For factory selection, each expert is evaluated in closed loop on 64 episodes from its training distribution; Table~\ref{tab:factory} evaluates every stage on these initial states, and the State and Vision columns of Table~\ref{tab:library} report the resulting final experts. A training-task expert is retained once it solves at least 90\% (state) or 80\% (vision) of these episodes; every variant passes within 3 seeds, with 7.8\% of state experts and 11.4\% of vision experts requiring more than one seed. Held-out-task experts serve solely as the oracle row of Table~\ref{tab:main} and are kept without threshold filtering. The 30 variants of each task are produced by fine-tuning the task's first state-based expert on the remaining 29 geometry variants.

\section{Expert library and evaluation splits}
\label{sec:supp_library}

\paragraph{Tasks.}
Table~\ref{tab:library} enumerates all 26 skill families and 182 tasks of the expert library (summarizing the 25 RoboDojo rearrangement tasks by benchmark dimension and representative examples). ManiSkill3~\cite{tao2025maniskill3} supplies 18 official tasks and 55 custom single-arm tabletop environments built for this work, mostly dynamic or articulated (balls, pucks, pendulums, doors, drawers, flaps, and levers). Meta-World~\cite{yu2019metaworld} supplies all 50 tasks, RoboDojo~\cite{chen2026robodojo} supplies 42 bimanual base tasks, and Isaac Lab~\cite{mittal2023orbit} supplies 17 reaching, lifting, opening, and assembly tasks across three robot arms. Each skill family is labeled \emph{dynamic} (D) if the object moves under momentum or requires hitting or interception, \emph{fine-grained} (F) if tolerance is sub-centimeter or contact must be sustained, and \emph{static} (S) otherwise.

\begin{table}[t]
  \centering
  \fontsize{6.8}{8.1}\selectfont
  \captionsetup{font=footnotesize,skip=4pt}
  \caption{\textbf{The 26 skill families and 182 tasks of the expert library} (Table~\ref{tab:stats} and Section~\ref{sec:factory}). Every task has 30 variants. \emph{State}, \emph{Vision}: closed-loop success rate (\%) of state-based and vision-based experts evaluated as in Table~\ref{tab:factory} (Appendix~\ref{sec:supp_impl}). $\dagger$: held out from base and writer training; their experts supply the oracle row of Table~\ref{tab:main} and are included in \emph{State} and \emph{Vision}. Held-out ManiSkill3 tasks are listed under their closest family; 55 of the 73 ManiSkill3 tasks are custom environments.}
  \label{tab:library}
  \renewcommand{\arraystretch}{1.04}
  \setlength{\tabcolsep}{2.5pt}
  \begin{tabularx}{\linewidth}{L{0.64in} L{0.73in} c r r r Y}
    \toprule
    Simulator & Skill family & Cat. & \# & State & Vision & Tasks \\
    \midrule
    ManiSkill3 & push \& pull & S & 5 & 98.9 & 96.8 & \texttt{\detokenize{PushCube, PullCube, PushT, PokeCube}}$\dagger$\texttt{\detokenize{, PullCubeTool}}$\dagger$ \\
    ManiSkill3 & pick \& place & S & 6 & 98.6 & 95.9 & \texttt{\detokenize{PickCube, PickCubeWidowXAI, PickSingleYCB, PlaceSphere, LiftPegUpright, TwoRobotPickCube}} \\
    ManiSkill3 & stack & S & 2 & 97.8 & 94.0 & \texttt{\detokenize{StackCube, TwoRobotStackCube}} \\
    ManiSkill3 & slide \& remove & S & 4 & 98.8 & 96.5 & \texttt{\detokenize{DrawTriangle, TileToMark, TileOutOfSlot, RingOffPost}} \\
    ManiSkill3 & open & S & 5 & 99.3 & 97.6 & \texttt{\detokenize{OpenDoor, OpenDrawer, OpenLid, OpenOneFlap, OpenTwoFlaps}} \\
    ManiSkill3 & close & S & 6 & 99.5 & 98.3 & \texttt{\detokenize{CloseDoor, CloseDrawer, CloseLid, CloseOneFlap, CloseTwoFlaps, CloseSlidingDoor}} \\
    ManiSkill3 & turn & S & 5 & 99.0 & 97.2 & \texttt{\detokenize{FlipLever, RotateValve, SetSlider, TurnCrank, TurnDial}} \\
    ManiSkill3 & insert \& assemble & F & 6 & 94.4 & 90.3 & \texttt{\detokenize{PegInsertionSide, PlugCharger, StackPyramid}}$\dagger$\texttt{\detokenize{, InsertTileInSlot, RingOnPost, PlaceRing}} \\
    ManiSkill3 & moving parts & D & 9 & 97.6 & 94.0 & \texttt{\detokenize{MoveDoor, MoveDrawer, MoveSlidingDoor, SlidingDoor, PeekDoor, PeekDrawer, PeekFlaps, PeekSlidingDoor, SwapFlaps}} \\
    ManiSkill3 & strike \& roll & D & 9 & 95.4 & 90.7 & \texttt{\detokenize{RollBall, HitMovingBall, SlidePuck, RedirectSlidingPuck, VolleyBall, RollToMovingGoal, PushMovingGoal, SpinWheel, SwingPendulum}} \\
    ManiSkill3 & stop \& catch & D & 12 & 96.1 & 91.7 & \texttt{\detokenize{StopBall, StopTwoBalls}}$\dagger$\texttt{\detokenize{, StopCart, StopPendulum, StopWheel, CatchFallingBall, CatchRollingBall, ReturnRollingBall}}$\dagger$\texttt{\detokenize{, KeepBallInZone, KeepPuckInZone, TrackRollingBall, TrackTarget}} \\
    ManiSkill3 & toss & D & 4 & 92.5 & 87.0 & \texttt{\detokenize{TossBall, TossMovingBin}}$\dagger$\texttt{\detokenize{, ThrowOverWall, ShootHoop}} \\
    Meta-World & reach & S & 2 & 99.8 & 99.0 & \texttt{\detokenize{reach, reach-wall}} \\
    Meta-World & push \& pull & S & 16 & 99.1 & 97.4 & \texttt{\detokenize{push, push-wall, push-back, coffee-push, coffee-pull, plate-slide, plate-slide-side, plate-slide-back, plate-slide-back-side, sweep, sweep-into, stick-push, stick-pull, handle-pull, handle-pull-side, lever-pull}} \\
    Meta-World & pick \& place & S & 7 & 98.0 & 94.7 & \texttt{\detokenize{pick-place, pick-place-wall, pick-out-of-hole, shelf-place, basketball, bin-picking}}$\dagger$\texttt{\detokenize{, hand-insert}}$\dagger$ \\
    Meta-World & press & S & 7 & 99.6 & 98.6 & \texttt{\detokenize{button-press, button-press-wall, button-press-topdown, button-press-topdown-wall, coffee-button, handle-press, handle-press-side}} \\
    Meta-World & open \& close & S & 9 & 99.0 & 97.5 & \texttt{\detokenize{door-open, door-close, drawer-open, drawer-close, window-open, window-close, faucet-open, faucet-close, box-close}}$\dagger$ \\
    Meta-World & turn \& lock & S & 3 & 97.6 & 95.1 & \texttt{\detokenize{dial-turn, door-lock}}$\dagger$\texttt{\detokenize{, door-unlock}}$\dagger$ \\
    Meta-World & insert \& assemble & F & 4 & 96.6 & 93.8 & \texttt{\detokenize{peg-insert-side, peg-unplug-side, assembly, disassemble}} \\
    Meta-World & strike & D & 2 & 96.4 & 93.5 & \texttt{\detokenize{soccer, hammer}} \\
    RoboDojo & rearrangement & S & 25 & 96.8 & 91.9 & Generalization, Memory, and Long-Horizon excluding conveyor, e.g., \texttt{\detokenize{stack_blocks, stack_bowls, swap_blocks, sweep_blocks, cover_blocks, push_T, swap_T, organize_table, hang_mugs, make_toast, play_tic_tac_toe, press_by_number, sort_nesting_dolls_by_size}} \\
    RoboDojo & precise insertion & F & 8 & 94.2 & 89.5 & Precision dimension: \texttt{\detokenize{insert_key, insert_tubes, plug_in_charger, deposit_coin, fasten_screws, play_Xylophone, build_tower, pour_balls_into_vase}} \\
    RoboDojo & instructed, open & F & 7 & 86.2 & 79.6 & \texttt{\detokenize{align_blocks}}$\dagger$\texttt{\detokenize{, general_pickup}}$\dagger$\texttt{\detokenize{, solve_equation}}$\dagger$\texttt{\detokenize{, stack_blocks_by_language}}$\dagger$\texttt{\detokenize{, classify_objects_by_language}}$\dagger$\texttt{\detokenize{, store_tools_in_toolbox}}$\dagger$\texttt{\detokenize{, pour_by_language}}$\dagger$ \\
    RoboDojo & conveyor picking & D & 2 & 90.2 & 84.0 & \texttt{\detokenize{match_and_pick_from_conveyor, pick_from_conveyor_by_image}}$\dagger$ \\
    Isaac Lab & reach, lift \& open & S & 10 & 98.4 & 95.0 & \texttt{\detokenize{Reach (Franka, Franka-OSC, UR10, OpenArm, OpenArm-Bi), Lift-Cube (Franka, OpenArm), Open-Drawer (Franka, OpenArm), Franka-Cabinet}} \\
    Isaac Lab & assembly & F & 7 & 95.6 & 92.6 & \texttt{\detokenize{Factory and Forge (PegInsert, GearMesh, NutThread each), AutoMate-Assembly}} \\
    \midrule
    \rowcolor{kpale}\multicolumn{7}{l}{\textbf{Total}: 26 families, 182 tasks (112 static S, 38 dynamic D, 32 fine-grained F); mean expert success State \textbf{96.9\%}, Vision \textbf{93.5\%}.} \\
    \bottomrule
  \end{tabularx}
\end{table}

\paragraph{Variants and writer specification.}
Each task's 30 variants vary object shape, size, mass, friction, and goal geometry across the ranges in Table~\ref{tab:geometry}, producing 30 distinct yet neighboring task deltas. Each writer prompt names the robot, goal, and action space (e.g., ``Franka Panda, end-effector delta pose and gripper. Two balls roll across the table; stop both of them inside the marked zone.'') together with initial frames from the policy's cameras. Every task has 16 LLM-authored and human-verified instruction paraphrases, split into 12 for training and 4 held out for \emph{Instr.}

\paragraph{Evaluation splits.}
\emph{Seen tasks} (Table~\ref{tab:main}) comprise 146 tasks: the 45 ML45 training tasks, 67 ManiSkill3 training tasks (without $\dagger$), and 34 RoboDojo training tasks (without $\dagger$), evaluated on unseen initial states.
\emph{In-task splits} test novel instances of trained skills: \emph{Instr.}\ evaluates all 146 seen tasks using held-out paraphrases; \emph{Params} evaluates the 67 seen ManiSkill3 tasks outside library geometry ranges (Table~\ref{tab:geometry}); and \emph{Objects} sorts the 78 YCB objects~\cite{calli2015ycb} in single-object ManiSkill3 picking by ID and holds out every fourth object (20 unseen objects vs.\ 58 training objects).
\emph{Out-of-task splits} hold out 19 complete tasks: 5 official Meta-World ML45 test tasks, 6 ManiSkill3 tasks (3 official and 3 custom dynamic, each related to but distinct from training skills), and all 8 RoboDojo Open tasks (where each episode draws fresh objects and goals specified by the episode instruction, with no released benchmark training data; the 30 library variants for the oracle row correspond to 30 such draws). Combining the 20 held-out objects and 19 held-out tasks yields the 39 unseen targets of Table~\ref{tab:code} (27 static, 4 dynamic, 8 fine-grained), evaluated under the fixed-goal protocol detailed in Appendix~\ref{sec:supp_baselines}.

\section{Baselines}
\label{sec:supp_baselines}
All learned baselines are trained on the writer's 163 training tasks, observe two RGB cameras and proprioception, and follow the evaluation protocol in Appendix~\ref{sec:supp_results}.

\begin{table}[t]
  \centering
  \begin{minipage}[t]{0.475\linewidth}
    \vspace{0pt}
    \centering\fontsize{7.6}{9.2}\selectfont
    \captionsetup{font=footnotesize,skip=4pt}
    \caption{\textbf{Geometry ranges of library variants and \emph{Params}.} Relative object scale; absolute distances, tolerances, and speeds. $\dagger$Static/dynamic. $^*$Dynamic only.}
    \label{tab:geometry}
    \renewcommand{\arraystretch}{1.57}
    \setlength{\tabcolsep}{3.5pt}
    \begin{tabularx}{\linewidth}{Y l l}
      \toprule
      Parameter & Library (30) & \emph{Params} split \\
      \midrule
      Object scale & 0.8--1.2 & 0.6--0.8, 1.2--1.4 \\
      Goal dist.\ (cm) & 10--30 & 30--40 \\
      Goal tol.\ (cm)$\dagger$ & 1.5--3.0 & 1.0--1.5 \\
      Object speed (m/s)$^*$ & 0.3--0.8 & 0.8--1.0 \\
      \bottomrule
    \end{tabularx}
  \end{minipage}\hfill
  \begin{minipage}[t]{0.495\linewidth}
    \vspace{0pt}
    \centering\fontsize{7.6}{9.2}\selectfont
    \captionsetup{font=footnotesize,skip=4pt}
    \caption{\textbf{Model calls and timing} (Section~\ref{sec:code}). \emph{Delay}: latency to first action. $^*$Primitive rate without inter-primitive vision feedback; $\pi_{0.5}$ predicts chunks at 50\,Hz.}
    \label{tab:timing}
    \renewcommand{\arraystretch}{1.12}
    \setlength{\tabcolsep}{3.0pt}
    \begin{tabularx}{\linewidth}{Y l r r}
      \toprule
      Method & LLM calls & Delay & Control \\
      \midrule
      CaP, priv.\ poses & 1 / task & 9\,s & 20\,Hz$^*$ \\
      CaP, vision & 1 / task & 14\,s & 20\,Hz$^*$ \\
      AOR & 1 / trial ($\leq 20$) & 16\,s & 20\,Hz$^*$ \\
      Direct & 1 / step & 2.4\,s & 0.4\,Hz \\
      $\pi_{0.5}$ & none (3.3B) & 0.09\,s & 50\,Hz \\
      \rowcolor{kpale}\textbf{\method (Ours)} & \textbf{1 / task} & \textbf{93\,s} & \textbf{60\,Hz} \\
      \bottomrule
    \end{tabularx}
  \end{minipage}
\end{table}

\paragraph{Expert (oracle), base policy, and nearest expert.}
For each held-out task or variant, \emph{Expert} runs the factory with shared base and projections frozen and fits only the task delta on test data with two on-policy rounds (yielding the 570 held-out-task experts used exclusively for this oracle; on RoboDojo Open, each variant is one fixed draw of objects and goal evaluated on new episodes of that draw).
\emph{Base policy} executes the shared network with a zero delta.
\emph{Nearest expert} embeds each test instruction via the base writer LLM without LoRA adapters (mean last-layer hidden state), retrieves the training task with highest cosine similarity on unseen tasks, executes its first variant's delta, and returns the exact task expert on seen tasks.

\paragraph{MT-Policy, $\pi_{0.5}$, and hypernetworks.}
\emph{MT-Policy} is a 4.4M-parameter FiLM-conditioned 4-layer MLP (1{,}024 hidden units) over the identical frozen visual features and relabeled training states $\mathcal{D}_\tau$.
For \emph{$\pi_{0.5}$}, we fine-tune the released checkpoint~\cite{pi05} jointly on 100 two-camera demonstrations per training task rolled out by our state-based experts (60k steps, batch size 64, default action chunking).
\emph{HyperZero}~\cite{rezaei2023hypernetworks}, \emph{T2L}~\cite{charakorn2025t2l}, and \emph{DISC}~\cite{disc2026} retain their published architectures and losses, trained on the 4{,}890 writer-training experts and their paraphrases to regress the 9{,}342 standardized delta coordinates from instruction embeddings (without scene images); like Nearest expert, they run per episode instruction on RoboDojo Open.

\paragraph{Code generation, protocol of Table~\ref{tab:code}, and timing.}
CaP~\cite{liang2023code} follows the two settings of CaP-X~\cite{capx2026} using its original prompts and the generic primitives of Section~\ref{sec:code}: privileged poses query simulator ground truth, whereas the vision setting runs open-vocabulary detection and segmentation across both calibrated cameras and triangulates 3D positions. AOR~\cite{aor2026} additionally rewrites its program from failure key frames for up to 20 trials (reporting the final program's success), and Direct~\cite{astra2026robodojo} queries the LLM for an end-effector command at every step. CaP and AOR use Claude Opus (except the Qwen3.5-9B row), while Direct uses GPT-6 Astra; three seeds correspond to three independent generations.
Unlike the anytime-success protocol of Table~\ref{tab:main} (which redraws objects and goals per Open episode), Table~\ref{tab:code} and the AOR comparison in Section~\ref{sec:exp_revise} fix one goal instance per task (keeping the first episode's objects and goal on Open across 50 unseen initial configurations) and judge success strictly on the final state. In both settings, \method is queried once per task and seed from the first episode's instruction and images. Table~\ref{tab:timing} summarizes latencies: emitting 9{,}342 weight tokens takes 93\,s (at roughly 100 tokens/s), after which the written policy runs closed-loop visual control at 16\,ms per step (60\,Hz).

\section{Additional results}
\label{sec:supp_results}

\paragraph{Evaluation volume and protocol.}
Every success rate in Tables~\ref{tab:main}, \ref{tab:code}, and~\ref{tab:writer}, Figure~\ref{fig:scaling}, and Section~\ref{sec:exp_revise} measures closed-loop success over 50 unseen-initial-state episodes per task across 3 training seeds (using one fixed set of evaluation seeds). A split of $n$ tasks therefore evaluates $150n$ episodes per method: 750 for ML45 test, 900 for Skills, 1{,}200 for Open, 3{,}000 for Objects, and 21{,}900 across the 146 seen tasks. Partial progress receives no credit, and privileged poses are supplied only where explicitly labeled. Except for the fixed-goal, final-state code-generation and AOR revision comparisons (Table~\ref{tab:code} and Section~\ref{sec:exp_revise}) and the fixed-draw Expert oracle on Open (Appendix~\ref{sec:supp_baselines}), episodes terminate as successful as soon as the task success condition holds.

\paragraph{Failure modes.}
Table~\ref{tab:failures} categorizes every failed episode of \method across out-of-task splits. On ML45 test and unseen ManiSkill3 skills, written policies typically localize the intended object and fail during contact or grasping (44.3\%) or after completing the first sub-goal (31.4\%). On RoboDojo Open (where 28 of 1{,}200 episodes succeed), 98.6\% of failures act on the wrong object or goal because every episode changes the target specified by language (e.g., ``the larger number'' or ``the tool matching the picture'') while the one-shot written network retains the first episode's target. The episode draw matches the first episode in 36 of 1{,}200 trials, where \method succeeds in 20 (with 8 additional successes on differing draws); the 1{,}156 failures on differing draws account for the wrong-target category, while the 16 failures on matching draws fall into the remaining three modes. Because a written MLP receives no runtime language tokens, per-episode goal switches constitute the main structural boundary of one-shot network writing.

\section{What the writer writes}
\label{sec:supp_deltas}
Across all 19 held-out tasks, the mean cosine similarity between the written delta and the oracle delta fitted afterwards on each task's own data is 0.71, compared with 0.38 for the nearest training expert's delta (for Open tasks, the fitted oracle corresponds to the first evaluation episode's draw). Breaking this down by benchmark, mean cosine similarity reaches 0.66 across the 11 ManiSkill3 and Meta-World held-out tasks and 0.78 on the 8 RoboDojo Open tasks.

\section{Revising a written network}
\label{sec:supp_revision}
Section~\ref{sec:exp_revise} summarizes failure-driven revision; this appendix specifies the complete protocol and additional diagnostics.

\paragraph{Failure record and training pairs.}
Each recorded failure comprises 8 equally spaced key frames from one camera, executed actions subsampled to 32 steps formatted to two decimal places, and the environment outcome (time limit reached, or which clause of the success condition failed). Conditioned on the instruction, initial scene images, its own 9{,}342 emitted weight tokens, and this failure trace, the writer generates a revised weight-token sequence.
To construct revision supervision without extra task engineering, each training expert is degraded in one of three ways: additive Gaussian noise on the standardized delta ($\sigma \in [0.5, 2]$ bins), resampling 5\%--30\% of tokens from another task's delta, or actuator miscalibration executing $g\,a+c$ instead of commanded action $a$ (gain $g \in [0.6, 1.5]$, offset $c$ up to 10\% of the action range). Any degraded network that still succeeds is discarded; failing networks roll out once to produce a failure record paired with the original expert as target. This yields 19k training pairs, on which the writer trains for one additional epoch under Eq.~\eqref{eq:write}; one unified model serves for both initial writing and revision.

\paragraph{Evaluation and miscalibrated robot.}
The AOR comparison in Section~\ref{sec:exp_revise} evaluates the five unseen ManiSkill3 skills whose initial written network scores below 50\% (\texttt{StopTwoBalls} is excluded), starting from the first attempt under the fixed-goal, final-state protocol of Table~\ref{tab:code} (Appendix~\ref{sec:supp_baselines}). For each seed, the first failed evaluation episode supplies the trace; after each revision, the updated policy is evaluated on 50 fresh episodes, and its first failure feeds the next round. One revision helps every task, most strongly on the two static skills where the first policy reaches the target object but applies contact at the wrong point, while the second and third revisions yield diminishing incremental gains.
The miscalibrated-robot evaluation in Section~\ref{sec:exp_revise} uses 11 pairs of Meta-World training tasks and actuator miscalibrations under which the initial written network fails (4.3\% average). Fitting an oracle delta with ground-truth knowledge of $(g, c)$ reaches 49.4\%. A single revision from one failed episode achieves 45.0\% (91\% of oracle) while altering only 3.1\% of weight tokens; 38\% of those edited tokens concentrate in the final output layer, which represents just 1.3\% of the delta. By comparison, estimating $(g, c)$ via least squares from commanded actions and end-effector motion in the same failed episode and inverting the affine map attains 38.7\%. Across 6 additional out-of-range miscalibration pairs (gain $0.4\text{--}0.6$ or $1.5\text{--}1.8$, offset $10\text{--}15\%$), one revision still recovers to 33.0\% against 46.8\% for the oracle delta.

\section{Held-out tasks}
\label{sec:supp_heldout}
\begin{figure}[t]
  \centering
  \includegraphics[width=\textwidth]{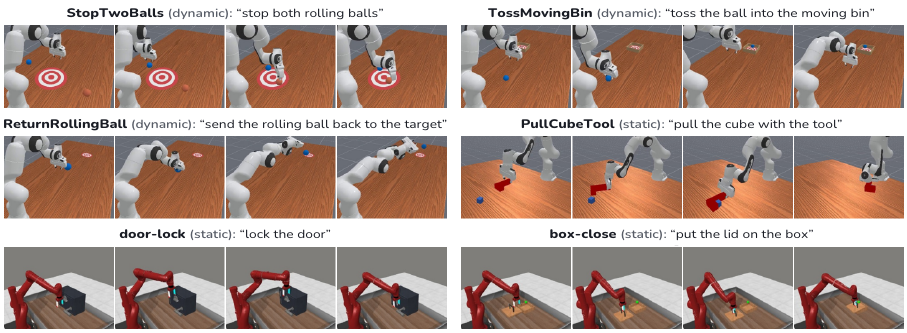}
  \caption{\textbf{Six of the 19 held-out evaluation tasks.} Four time-ordered frames from a successful oracle expert rollout per task across ManiSkill3 (top two rows) and Meta-World (bottom row).}
  \label{fig:heldout}
\end{figure}

Figure~\ref{fig:heldout} illustrates six of the 19 held-out evaluation tasks. The three custom dynamic ManiSkill3 skills differ from their training-library relatives in timing structure: intercepting two moving objects instead of one (\texttt{StopTwoBalls}), aiming at a moving receptacle (\texttt{TossMovingBin}), and returning an incoming ball to a target rather than simply stopping it (\texttt{ReturnRollingBall}). The static held-out tasks require task-specific approach geometries or contact points, such as manipulating a hooked tool (\texttt{PullCubeTool}), engaging a latch on the far side of a door (\texttt{door-lock}), or seating a lid squarely onto a box (\texttt{box-close}).

\section{Further experiments}
\label{sec:supp_further}

\begin{table}[t]
  \centering
  \begin{minipage}[t]{0.505\linewidth}
    \vspace{0pt}
    \centering\fontsize{7.5}{9.0}\selectfont
    \captionsetup{font=footnotesize,skip=4pt}
    \caption{\textbf{Failure modes of written networks} on out-of-task splits (share of failed episodes, \%; Appendix~\ref{sec:supp_results}).}
    \label{tab:failures}
    \renewcommand{\arraystretch}{1.16}
    \setlength{\tabcolsep}{3.0pt}
    \begin{tabularx}{\linewidth}{Y r r}
      \toprule
      Failure mode & ML45+Skills & Open \\
      \midrule
      Wrong object or goal & 9.7 & 98.6 \\
      Right target, contact/grasp fails & 44.3 & 0.7 \\
      First sub-goal reached, stalls & 31.4 & 0.5 \\
      No contact before time limit & 14.6 & 0.2 \\
      \midrule
      \rowcolor{kpale}\textbf{Failed episodes} & \textbf{1{,}212} & \textbf{1{,}172} \\
      \bottomrule
    \end{tabularx}
  \end{minipage}\hfill
  \begin{minipage}[t]{0.465\linewidth}
    \vspace{0pt}
    \centering\fontsize{7.5}{9.0}\selectfont
    \captionsetup{font=footnotesize,skip=4pt}
    \caption{\textbf{Held-out skill families.} Zero-shot success (\%) when an entire family is excluded from base and writer training.}
    \label{tab:heldout_families}
    \renewcommand{\arraystretch}{1.16}
    \setlength{\tabcolsep}{2.8pt}
    \begin{tabularx}{\linewidth}{Y r r r r}
      \toprule
      Method & toss & turn & press & Mean \\
       & {\scriptsize MS3(4)} & {\scriptsize MS3(5)} & {\scriptsize MW(7)} & {\scriptsize 16} \\
      \midrule
      Expert (oracle) & 88.5 & 94.0 & 96.6 & 93.8 \\
      \midrule
      Nearest expert & 2.5 & 9.2 & 21.4 & 12.9 \\
      DISC & 4.0 & 12.4 & 26.0 & 16.3 \\
      \rowcolor{kpale}\textbf{\method (Ours)} & \textbf{9.5} & \textbf{20.8} & \textbf{35.1} & \textbf{24.3} \\
      \bottomrule
    \end{tabularx}
  \end{minipage}
\end{table}

\paragraph{Held-out skill families.}
To test generalization when an entire skill family is absent from training, we hold out three complete families from Table~\ref{tab:library} one at a time: \emph{toss} (4 ManiSkill3 tasks), \emph{turn} (5 ManiSkill3 tasks), and \emph{press} (7 Meta-World tasks), retraining both the shared base and the writer from scratch (one seed per family). As summarized in Table~\ref{tab:heldout_families}, \method averages 24.3\% across the 16 excluded tasks, outperforming DISC (16.3\%) and Nearest expert (12.9\%) while trailing oracle experts (93.8\%). The dynamic \emph{toss} family proves hardest for every method (9.5\% for \method).

\paragraph{Demonstrations for $\pi_{0.5}$.}
Scaling the fine-tuning dataset of $\pi_{0.5}$ across 25, 50, 100, 200, and 400 demonstrations per training task raises seen-task success (unweighted mean of the three seen-task benchmark columns in Table~\ref{tab:main}) from 41.6\% to 49.2\%, 55.0\%, 58.7\%, and 60.3\%, while held-out average success rises only modestly from 15.1\% to 17.0\%, 17.8\%, 18.9\%, and 19.1\%.

\paragraph{Format study at rank 8.}
Repeating the 45-task ManiSkill3 policy-format ablation in Section~\ref{sec:ablation} (28-dimensional 4-step action chunks) at rank $r=8$ (9{,}468 parameters per task) yields 31.4\% for post-hoc compression, 81.0\% for the joint fit, and 85.1\% and 86.9\% after one and two on-policy DAgger rounds, while the zero-delta base and unconstrained 930k-parameter independent policies remain at 41.2\% and 97.7\%.

\paragraph{Cross-seed variance.}
Across the three training seeds, the standard deviation of the held-out average in Table~\ref{tab:main} is 0.5 points for \method, 0.9 for DISC, 0.8 for T2L, 0.8 for HyperZero, 1.1 for MT-Policy, 1.2 for $\pi_{0.5}$, 0.5 for Nearest expert, and 0.4 for the base policy. A paired bootstrap over tasks within each split gives a 95\% confidence interval of $[2.7, 10.5]$ points for the margin between \method and DISC.

\section{Further related work}
\label{sec:supp_related}
HyperVLA~\cite{xiong2025hypervla} embeds a hypernetwork inside a vision-language-action model that maps an instruction and initial image to a compact task-specific policy executed at every step, trained end to end on demonstrations rather than supervised by verified neural experts. GenSim~\cite{wang2024gensim} and RoboTwin 2.0~\cite{chen2026robotwin} use language models to synthesize simulation tasks or scripted controllers that generate demonstrations for visuomotor policies. Residual reinforcement learning~\cite{johannink2019residual} learns a policy correction on top of a fixed base controller. Beyond robotics, SANE~\cite{schurholt2024sane} learns task-agnostic weight-space representations for sampling neural networks, and RPG~\cite{wang2025rpg} generates full parameter vectors via a recurrent diffusion model.

\section{Reproducibility and release}
\label{sec:supp_release}

\paragraph{Parameter and token accounting.}
In the multi-simulator library and writer, the shared policy head outputs 14 coordinates for every embodiment; embodiments with fewer action dimensions use a prefix of the output and mask unused coordinates, preserving one uniform delta size and token count across simulators. Under this 14-output shared-head convention (Tables~\ref{tab:param_count} and~\ref{tab:rank}), a rank-$r$ delta has $N(r)=(r+1)\times1{,}038$ parameters: 2{,}076 at $r=1$, 5{,}190 at $r=4$, and 9{,}342 at $r=8$. Every writer training and inference sequence at $r=8$ therefore contains exactly 9{,}342 weight tokens, including all ManiSkill3 tasks. By contrast, the standalone 45-task ManiSkill3 policy-format ablation (Section~\ref{sec:ablation} and Appendix~\ref{sec:supp_further}) predicts 4-step chunks of 7-dimensional actions (28 outputs), yielding $(r+1)\times1{,}052$ parameters (2{,}104 at $r=1$ and 9{,}468 at $r=8$).

\paragraph{Video provenance.}
Every robot rollout shown in the ancillary video \texttt{netscribe\_supp\_video.mp4} is a closed-loop execution of a vision-based policy whose task delta was written token by token by Qwen3.5-9B. Scripted controllers and state-based experts are used solely inside the factory to construct training labels and never execute in the video; all scenes follow the same evaluation protocol reported in the main tables.

\paragraph{Complete open-source release.}
We commit to releasing the complete artifact suite publicly, including:
\begin{itemize}
  \item training configurations and complete task and scene manifests across all four simulators;
  \item per-scene and per-task evaluation results across all random seeds;
  \item training logs, evaluation logs, and episode trajectories;
  \item checkpoints for the shared base network, expert library, and VLM writers;
  \item evaluation scripts and configurations required to reproduce every table and figure;
  \item complete intervention and failure-revision logs, including unsuccessful revisions;
  \item rendered rollout videos alongside the narrated supplementary video; and
  \item regeneration scripts for all plots, tables, and benchmark aggregations.
\end{itemize}

\end{document}